\documentclass{article}
\PassOptionsToPackage{numbers,sort&compress}{natbib}
\usepackage[preprint]{neurips_2026}
\usepackage[T1]{fontenc}

\usepackage[utf8]{inputenc}
\usepackage{amsmath,amssymb}
\usepackage{graphicx,booktabs,tabularx}
\usepackage{pifont,xcolor}
\usepackage{microtype}
\usepackage[section,below]{placeins}
\usepackage{xurl}
\usepackage[hidelinks]{hyperref}
\newcommand{\cmark}{\ding{51}}
\newcommand{\xmark}{\ding{55}}
\hypersetup{
  pdftitle={AIGENT: AI Governance Enforcement via Non-Invasive Classification of Machine Learning Workloads},
  pdfauthor={Ziji Chen, Ondrej Bajgar, Timothy Fist, Maike Osborne, Noa Zilberman},
  pdfkeywords={ML workload classification, AI governance, host telemetry, time-series classification, HPC, cloud computing}
}

\usepackage{latexml}
\iflatexml
\usepackage{authblk}
\title{AIGENT: AI Governance Enforcement via Non-Invasive Classification of Machine Learning Workloads}
\author[1]{\href{https://orcid.org/0009-0002-7112-9656}{Ziji Chen}\thanks{Corresponding author: \href{mailto:ziji.chen@eng.ox.ac.uk}{ziji.chen@eng.ox.ac.uk}}}
\author[1,2]{\href{https://orcid.org/0000-0002-6208-1534}{Ondrej Bajgar}}
\author[1]{\href{https://orcid.org/0000-0002-5753-245X}{Timothy Fist}}
\author[1]{\href{https://orcid.org/0000-0003-1959-012X}{Maike Osborne}}
\author[1]{\href{https://orcid.org/0000-0002-3655-2873}{Noa Zilberman}\thanks{Corresponding author: \href{mailto:noa.zilberman@eng.ox.ac.uk}{noa.zilberman@eng.ox.ac.uk}}}
\affil[1]{Department of Engineering Science, University of Oxford, Oxfordshire, UK}
\affil[2]{Artificial Intelligence Center, Czech Technical University in Prague, Czechia}
\else
\title{AIGENT: AI Governance Enforcement\\
via Non-Invasive Classification of\\
Machine Learning Workloads}
\author{%
  \href{https://orcid.org/0009-0002-7112-9656}{Ziji Chen}\textsuperscript{1,*}\quad \href{https://orcid.org/0000-0002-6208-1534}{Ondrej Bajgar}\textsuperscript{1,2}\quad \href{https://orcid.org/0000-0002-5753-245X}{Timothy Fist}\textsuperscript{1}\quad \href{https://orcid.org/0000-0003-1959-012X}{Maike Osborne}\textsuperscript{1}\quad \href{https://orcid.org/0000-0002-3655-2873}{Noa Zilberman}\textsuperscript{1,*}\\[4pt]
  \normalfont\small\textsuperscript{1}Department of Engineering Science, University of Oxford, Oxfordshire, UK\\
  \normalfont\small\textsuperscript{2}Artificial Intelligence Center, Czech Technical University in Prague, Czechia\\[3pt]
  \normalfont\small\textsuperscript{*}Corresponding authors\quad
  \href{mailto:ziji.chen@eng.ox.ac.uk}{ziji.chen@eng.ox.ac.uk}\quad
  \href{mailto:noa.zilberman@eng.ox.ac.uk}{noa.zilberman@eng.ox.ac.uk}%
}
\fi

\begin{document}
\raggedbottom
\maketitle

\begin{abstract}

Recent artificial intelligence regulations increasingly set legal obligations on governance-relevant properties of machine learning workloads. Determining these properties is particularly challenging in cloud and high-performance computing infrastructures, where virtual machines and containers conceal workload semantics from the host.
To address this challenge, we propose \textbf{AIGENT}, a non-invasive, operator-side framework that infers workload \emph{phase}, \emph{type}, \emph{task}, \emph{model}, and combined \emph{model--task} categories using only host-level telemetry collected outside the virtualisation boundary. By combining feature selection via Extra Trees with temporal modelling using Gaussian Processes, Long Short-Term Memory networks, Transformer networks, and convolution-augmented Transformer (Conformer) networks, we demonstrate that host-visible telemetry contains sufficient information to distinguish these workload properties reliably.
Our evaluation shows that the Conformer classifier achieves 99.84\% accuracy and 99.83\% weighted F1 for coarse-grained type classification (large language model (LLM) vs.\ non-LLM), 97.62\% accuracy for fine-grained model--task classification, and an inference latency of $\approx$1.5\,ms per input sequence. Beyond regulatory verification, classification-aware scheduling reduces aggregate workload execution time by 3.59\% compared with the average random-placement baseline on a high-performance cluster testbed. These results demonstrate the feasibility of privacy-preserving, real-time inference of governance-relevant machine learning workload properties, providing a practical foundation for AI governance and workload-aware infrastructure management.

\end{abstract}

\section{Introduction}\label{sec:Introduction}

Machine learning (ML) is increasingly used in scientific computing and safety-critical applications, raising concerns about the safety and reliability of deployed systems~\cite{ashmore2021,kempkes2026}. Emerging artificial intelligence (AI) regulations require information about specific properties of ML workloads, as these properties determine which governance requirements apply. Depending on the workload, regulatory obligations may include reporting large-scale training runs, conducting safety evaluations and adversarial testing, incident reporting, and complying with additional requirements for AI deployed in high-risk domains.
For example, the European Union (EU) AI Act~\cite{EUAIAct2024} introduces compute-based obligations for certain general-purpose AI model trainings and imposes additional requirements on high-risk AI systems. In the United States, Executive Order (EO) 14110 established reporting requirements for frontier model training and directed infrastructure-as-a-service (IaaS) providers to report large-scale AI training activities~\cite{eo_ai_2023}.\footnote{EO 14110 was rescinded in January 2025. The Department of Commerce withdrew its proposed IaaS rule in December 2025~\cite{BISIaaSWithdrawal2025}.} Similar compute-based legislation has since been adopted by California's SB53~\cite{SB53} and New York's RAISE Act~\cite{RAISE}. South Korea's AI Basic Act and its implementing decree use the total amount of computation spent on training (a cumulative $10^{26}$ floating-point operations, FLOP) as one of three criteria that an AI system must meet to trigger safety obligations~\cite{KoreaAIBasicActDecree2026}. Beyond training compute, workload type can also determine which regulatory requirements apply to infrastructure operators. A November 2026 US Bureau of Industry and Security rule establishes licensing requirements for certain advanced semiconductors used to provide significant remote compute access to companies headquartered in Macau or in Country Group D:5 destinations (e.g.\ China), with an exception for commercial recommender systems~\cite{BISRemoteCompute2026}. Together, these developments highlight the growing need for AI governance frameworks that require reliable information about the workloads being trained and deployed.

Despite their differences, these regulatory frameworks share a common technical challenge: they assume that governance-relevant properties of ML workloads can be determined, yet offer limited guidance on how to verify them independently. In practice, regulators rely largely on self-declarations from AI developers and deployers. As the number of workloads subject to regulatory obligations grows, scalable mechanisms for independent verification become increasingly important. Such mechanisms should provide evidence of relevant workload properties without requiring access to proprietary code, datasets, model parameters, or other intellectual property.

Compute providers are ideally positioned to close this gap.
A small number of hyperscale cloud providers, including Amazon Web Services, Microsoft Azure, and Google Cloud, together control roughly 70\% of the global IaaS market~\cite{gartner2025}. 
This concentration places them in a strong position to serve as intermediaries for regulatory reporting and ML workload auditing~\cite{heim2024governing}.
As reporting and know-your-customer (KYC)-style obligations for compute providers expand, the effectiveness of this intermediary role depends on their ability to independently identify the characteristics of hosted workloads.
This requires reliable evidence beyond information disclosed by tenants.

This is far from trivial in modern virtualised environments. Many AI-driven scientific workloads run inside virtual machines (VMs) or containers on shared physical machines, referred to as hosts. 
Containers share the underlying operating-system kernel, so operators may access process names, command lines, or file metadata. 
However, such information is user-controlled and may not accurately reflect the underlying workload.
Its availability also varies across deployments, making it an unreliable basis for independently verifying tenant declarations.
VMs, by contrast, provide stronger isolation by running workloads inside separate guest operating systems. 
While essential for security and privacy, this isolation similarly prevents infrastructure operators from directly observing the code, models, or data associated with workloads.
These constraints motivate a privacy-respecting approach that infers workload characteristics solely from host-level telemetry, without requiring access to VM or container internals.

\begin{figure}[htbp]
    \centering
    \includegraphics[width=\linewidth]{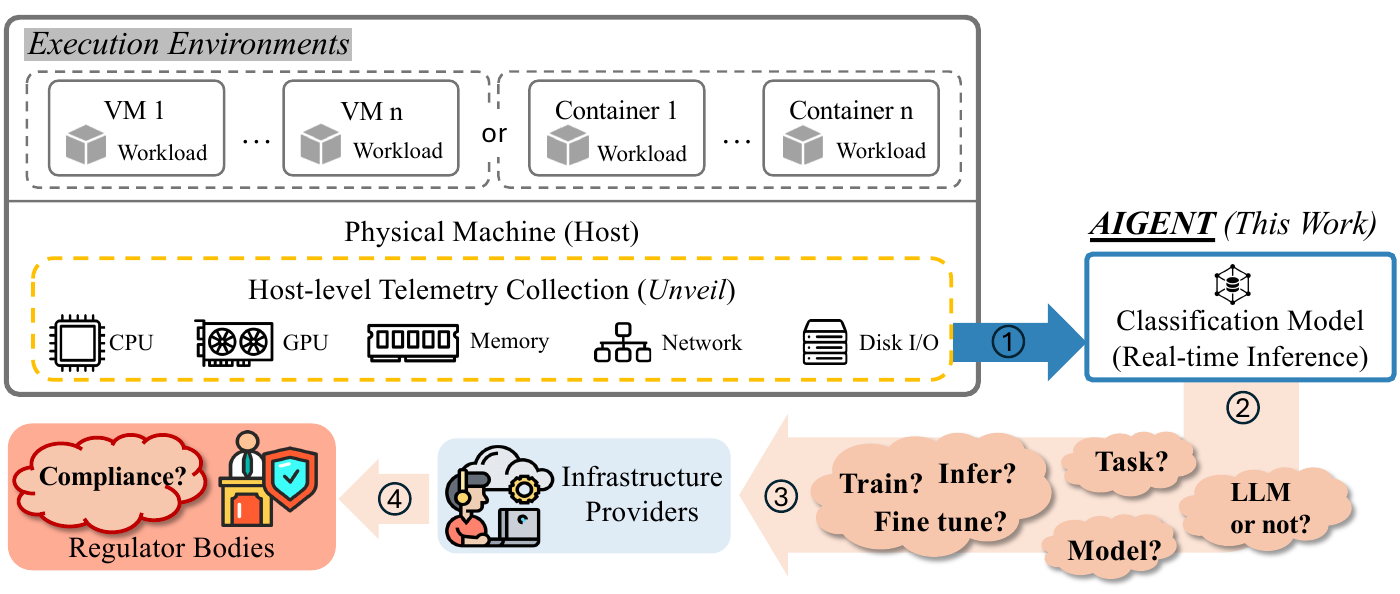}
    \caption{Overview of the proposed ML workload classification framework (AIGENT) and its role in AI governance.}
    \label{fig:cls_framework}
\end{figure}

To this end, we propose \textbf{AIGENT} (AI Governance ENforcemenT), a non-invasive, real-time classification framework that infers properties of ML workloads directly from host-visible telemetry, including CPU, GPU, memory, storage, and network metrics.
As shown in Figure~\ref{fig:cls_framework}, host-level metrics collected outside VMs or containers are processed by classifiers to identify the workload's type, execution phase, model architecture, and task.
The inferred characteristics provide independent evidence to corroborate tenant declarations and support regulatory compliance without requiring access to tenant code, data, or model parameters.
The classification results can be used by compute providers for compliance assessment and reporting and, where required, shared with regulators.

Beyond supporting technical AI governance, the same semantic visibility can also support infrastructure optimisation.
Cloud and high-performance computing (HPC) infrastructures are heterogeneous in cost, performance, and energy efficiency. Knowing what is running on each host enables schedulers to place workloads more effectively. On an HPC testbed, classifier-informed scheduling reduces aggregate execution time by 3.59\%, lowering infrastructure costs while improving overall resource utilisation.
In summary, the contributions of this paper are as follows:

\textbf{1.} We show that infrastructure providers are well placed to support effective AI governance by determining governance-relevant properties of ML workloads, motivating non-invasive, operator-side workload verification based solely on host-level telemetry.

\textbf{2.} We present AIGENT, a non-invasive, operator-side ML workload classification framework, together with a multi-level classification hierarchy spanning phase, type (large language model, LLM, versus non-LLM), task, model, and combined model--task categories. 

\textbf{3.} We demonstrate that AIGENT achieves high accuracy and real-time performance. The Conformer-based classifier exceeds 99\% accuracy on the three coarser-grained targets (type, phase, and task) and attains over 97.6\% accuracy on the more challenging model and model--task targets, while maintaining millisecond-scale inference latency.

\textbf{4.} We show that the operator-side semantic visibility enabled by non-invasive workload classification also benefits infrastructure management. It enables workload-aware scheduling, reducing aggregate execution time by 3.59\% on an HPC testbed.

\section{Background and related work}\label{sec:BackgroundandRelatedWork}

\subsection{AI governance and workload verification}\label{sec:AIGovernanceandWorkloadVerification}

Recent work in AI governance has identified compute providers as potential intermediaries for regulatory oversight.
Sastry et al.~\cite{sastry2024computing} argue that compute is a particularly tractable governance lever because it is detectable, excludable, and quantifiable.
Heim et al.~\cite{heim2024governing} further propose that cloud providers could support regulatory objectives through mechanisms such as compute accounting and workload classification. 
Both studies acknowledge that verifying fine-grained properties of AI workloads remains technically challenging.
Workload verification is therefore treated as a desirable policy capability rather than one that has been demonstrated in practice.

\subsection{Inference from infrastructure telemetry}

Hardware performance counters and other system-level signals have been used to detect performance inefficiencies in AI systems~\cite{unveil} and to identify ML training deliberately disguised as other computational activity~\cite{RahmanDetecting}.
These studies demonstrate that infrastructure telemetry can expose semantically meaningful properties of a workload even when its internal implementation is not directly observed.
This motivates the possibility of using provider-visible telemetry not only for performance monitoring, but also for workload verification.

\subsection{Workload classification from infrastructure telemetry}

A key prerequisite for workload verification is the ability to identify what type of workload is running and to infer its relevant execution properties.
Workload classification provides this capability by mapping observable system behaviour to semantic workload labels.
It has long been studied for performance optimisation and resource management~\cite{Mishra,ShishiraWorkload}.
More recent approaches increasingly combine ML models with temporal telemetry to improve classification accuracy and capture workload dynamics~\cite{10.1145/3412841.3442068,https://doi.org/10.1002/cpe.7720}.

\begin{table}[htbp]
\centering
\renewcommand{\tabularxcolumn}[1]{m{#1}}
\caption{Comparison with representative studies on workload classification using hardware telemetry.}
\label{tab:related_work}
\begin{tabularx}{\linewidth}{
    @{}
    >{\raggedright\arraybackslash}m{0.29\linewidth}
    >{\raggedright\arraybackslash}X
    >{\centering\arraybackslash}m{0.17\linewidth}
    @{}
}
\toprule
\textbf{Work} & \textbf{Classification targets} & \textbf{Virtualised workloads} \\
\midrule
Stefanini et al.~\cite{stefanini2019vmbehavior} & Web servers vs SQL servers & \cmark \\
Presser~\cite{presser2022realtime} & HPC benchmark applications & \xmark \\
Tang et al.~\cite{Tang_2022} & Model architecture & \xmark \\
Rodriguez-Bahena et al.~\cite{rodriguezbahena2024cce} & AI vs non-AI workloads & \xmark \\
Rahman and Tajdari~\cite{RahmanDetecting} & ML training vs other workloads & \xmark \\
\midrule
\textbf{AIGENT (this work)}
& Type (LLM vs non-LLM),\newline
  Phase (training, fine-tuning, inference),\newline
  Task, model, and combined model--task
& \cmark \\
\bottomrule
\end{tabularx}
\end{table}

One line of research has focused on broad, non-ML-specific categories.
As summarised in Table~\ref{tab:related_work}, Stefanini et al.~\cite{stefanini2019vmbehavior} distinguished between virtualised server roles, such as web servers and database servers, using resource metrics collected outside the VM.
Such roles have markedly different resource profiles, but ML workloads share similar accelerator-intensive behaviour and differ more in finer-grained properties that their approach does not address.
Motivated by the detection of illicit workloads on HPC systems, Presser~\cite{presser2022realtime} classified HPC benchmark applications in real time using only telemetry available out-of-band via Redfish, but considered neither ML workloads nor virtualised environments.

As ML workloads became more prevalent, subsequent studies focused specifically on their classification. 
Rodriguez-Bahena et al.~\cite{rodriguezbahena2024cce} used hardware performance counters to separate AI/ML workloads from non-AI workloads with high accuracy.
However, their target was a coarse binary distinction rather than different ML workload types.
Tang et al.~\cite{Tang_2022} went further by identifying deep learning model architectures from GPU telemetry.
Their evaluation included scientific architectures such as SchNet and DimeNet for molecular property prediction.
Nevertheless, their classification target was limited to model architecture.
Identifying model architecture alone is insufficient for governance-oriented workload verification, which also requires distinguishing how a model is being used, including its execution phase and task.

Critically, these ML-focused studies assume visibility into the workload's execution environment.
Whether fine-grained ML workload properties can be inferred using only telemetry collected outside the VM or container boundary therefore remains unexplored.

\section{Motivation}\label{sec:Motivation}

Many AI regulations impose obligations based on specific workload characteristics~\cite{EUAIAct2024,eo_ai_2023,cac_generative_ai_2023}, creating a need for independent workload verification.
This need is particularly relevant to compute providers hosting large-scale ML training, including commercial cloud platforms and HPC centres.

The most fundamental property that requires verification is workload \emph{phase}. 
Compute can accumulate during any phase, especially as inference-time scaling becomes more common. 
But the EU AI Act's $10^{25}$ FLOP threshold counts only compute used for training~\cite{EUAIAct2024}. 
An equivalent amount of compute consumed during inference does not count towards this threshold.
The European Commission's guidelines further identify fine-tuning compute exceeding one third of the original model's training compute as an indicative criterion for determining whether a downstream modifier becomes a model provider~\cite{EUAIActGPAIGuidelines2025}.
Distinguishing training, fine-tuning, and inference is therefore a necessary first step before any compute-based obligation can be verified.

Another important property is workload \emph{type}. Recent AI governance discussions place significant attention on large general-purpose models, including LLMs. Distinguishing between LLM and non-LLM workloads provides a coarse but policy-relevant classification.

More detailed regulatory requirements often depend on the application context. For example, the EU AI Act identifies application domains such as healthcare and critical infrastructure as high risk and imposes additional requirements on capabilities such as remote biometric identification (RBI) and emotion recognition~\cite{EUAIAct2024}. 
Similarly, US policy initiatives have addressed AI risks in areas such as biosecurity, cybersecurity, and critical infrastructure.
Executive Order 14110 (2023) outlined measures including safety evaluations and reporting requirements, and directed the Department of Commerce to propose reporting rules for certain large-scale AI training activities involving US IaaS providers~\cite{eo_ai_2023}.
Fundamental ML \emph{task}s serve as the building blocks of these applications. Applications in regulated domains are implemented through tasks such as classification, segmentation, recognition, question answering, and generation. Consequently, identifying the workload task provides evidence about the application context relevant to governance, regulatory compliance, and infrastructure management.

Finally, regulatory obligations can also attach to specific \emph{model} identities rather than broad categories. 
Under Article~51 of the EU AI Act, a general-purpose AI model is classified as carrying systemic risk, triggering additional obligations under Article 55 such as adversarial testing and incident reporting, either through the same compute-based presumption discussed above or through a Commission designation based on factors such as parameter count, modalities, and level of autonomy~\cite{EUAIAct2024}. 
As of June 2025, 33 publicly announced AI models from 12 developers have crossed the compute threshold alone~\cite{epochai2025}. Consequently, distinguishing only broad workload types (e.g.\ LLM versus non-LLM) is insufficient for verifying these obligations. Infrastructure providers must instead determine the identity of the model being trained or deployed. We therefore include model classification as a distinct level in our hierarchy. We further consider combined \emph{model--task} classification, which captures both dimensions and supports more precise compliance reporting.

Together, these dimensions motivate the classification hierarchy studied in this work. In this paper, our goal is to classify virtualised ML workloads along these five targets.

\section{Methodology}\label{sec:methodology}

\begin{figure}[htbp]
    \centering
    \includegraphics[width=\linewidth]{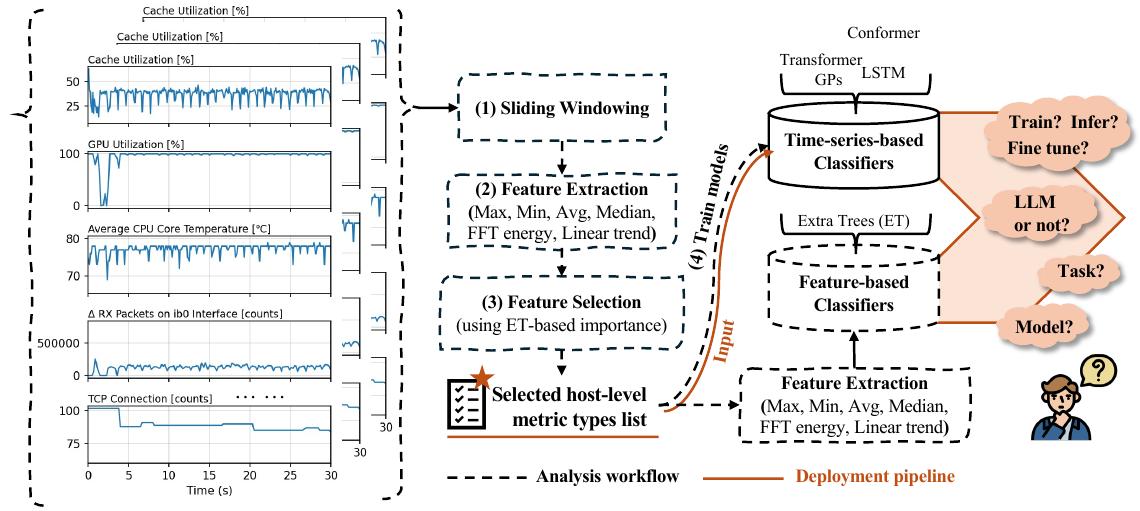}
    \caption{Analysis workflow (black dashed) and deployment pipeline (amber solid) for ML workload classification after host-level telemetry collection.}
    \label{fig:method_flow}
\end{figure}

Consider a compute provider that needs to assess whether a running virtualised workload is subject to regulatory requirements. Since the workload executes inside a VM or container, the provider relies on host-level hardware telemetry rather than tenant-visible information. 
The classifier is first trained offline, using collected telemetry to identify informative metrics and learn to distinguish workload properties; the trained classifier is then deployed to perform real-time inference on live telemetry. As shown in Figure~\ref{fig:method_flow}, the offline training analysis consists of four stages:
(1)~\textit{sliding-window segmentation} of host-level telemetry to preserve temporal locality;
(2)~\textit{statistical and spectral feature extraction} within each window to capture steady-state and dynamic system behaviour; 
(3)~\textit{feature selection using Extra Trees (ETs)} to identify the most informative telemetry metrics while reducing redundancy; and 
(4)~\textit{classifier training and evaluation} across different workload classification targets.

For deployment, only the telemetry metrics selected by offline analysis are collected. Depending on the classifier, the telemetry stream is either transformed into statistical feature vectors for feature-based classifiers or directly used as time-series input for sequence-based classifiers. The trained classifier then predicts workload properties, including phase, type, task, model, and model--task category, in real time. Only the final inference pipeline is performed at deployment.

\textbf{Sliding-window segmentation.}
The telemetry stream is divided into overlapping windows of fixed duration $\Delta t$ (1\,s in the final configuration; see Appendix~\ref{app:feature_grid}).
A high overlap ratio preserves temporal continuity, reduces boundary effects between adjacent windows, and increases samples for downstream learning. Each window captures localised system dynamics and provides sufficient temporal context to distinguish short-term workload behaviours such as training iterations or inference bursts. These windows serve as atomic samples for feature extraction and classification.

\textbf{Feature extraction.}
For each metric and time window, a set of descriptive statistics, including maximum, minimum, mean, median, and linear trend coefficients, is computed. These statistics summarise the magnitude and temporal evolution of resource utilisation within each window. Additionally, Fast Fourier Transform (FFT)-based energy is extracted across fixed frequency bands to capture periodic utilisation patterns that are associated with iterative ML computations and are not reflected by time-domain statistics alone. The resulting feature vector $x_w$ for each window $w$ integrates multivariate behaviours across the CPU, GPU, memory, storage, power, and network subsystems, forming the basis for feature selection and classifier development.

\textbf{Feature importance and selection.}~\label{sec:feature_grid_results}
We employ an ET-based ensemble to estimate feature importance and select informative, non-redundant host-level metrics. ETs efficiently capture non-linear interactions among heterogeneous telemetry features while providing robust feature-importance estimates. The procedure combines impurity-based and performance-based importance measures and applies statistical filtering for robustness.

\textit{Dual importance measures:}
First, we train class-balanced ET-based classifiers with 256 estimators and compute two complementary importance scores for each feature~$f$: 
the \emph{Gini importance}, which quantifies the average impurity reduction contributed by~$f$ across trees, 
and the \emph{permutation importance}, which measures the drop in model~F1 when~$f$ is randomly shuffled:
\[
I^{(gini)}_f = \frac{1}{T} \sum_{t=1}^T \Delta G_t(f), 
\qquad
I^{(perm)}_f = \mathbb{E}[\,\Delta \text{F1}(f)\,].
\]

\textit{Global ranking and robustness:}
Second, the two measures are fused via a weighted Borda scheme:
\[
S_f = \alpha (M+1 - r^{(perm)}_f) + \beta (M+1 - r^{(gini)}_f),
\]
where $\alpha=1$ and $\beta=0.5$ weight the permutation- and Gini-based rankings (normalised weights $\alpha$ = 2/3 and $\beta$ = 1/3). 
Permutation importance is weighted twice as strongly because it directly reflects predictive performance and better captures practical feature utility, whereas Gini importance provides stability by offsetting variance and sampling noise in permutation estimates.

To improve reliability, we further apply a one-sided confidence filter based on a $z$-score bound:
\[
I^{(perm)}_{\text{lower}} = \mu_f - z \cdot \frac{\sigma_f}{\sqrt{n_{\text{repeats}}}}, 
\quad 
I^{(perm)}_{\text{lower}} > 0,
\]
retaining only statistically reliable features.

Next, we prune redundant features using a correlation-based filter that removes one feature from each pair with $|\rho(f_i, f_j)| > \tau$. Correlation pruning reduces feature redundancy and model complexity while preserving complementary information, yielding a compact yet diverse feature set.

\textit{Optimal subset selection:}
We construct `front-$N$' curves (macro-F1 versus feature count~$N$) and choose the smallest $N$ satisfying
$\text{macro-F1}(N) \ge 0.99 \times \max_N \text{macro-F1}(N)$. 
This criterion favours compact feature subsets while preserving near-optimal predictive performance. The 99\% threshold avoids retaining marginally useful features that provide negligible performance gains. The union of all selected subsets across classification targets forms the final feature shortlist.

\textit{Result:}
During grid search, we maximise the average macro-F1 across the five classification targets. The search space and hyperparameter ranges are provided in Appendix~\ref{app:feature_grid}.
The best-performing configuration uses a 1\,s sliding window, a $z$-score confidence level of~1.645, 
and a redundancy threshold $\tau=0.95$, yielding an average cross-validated macro-F1 of~0.9999 during feature-selection optimisation. 
The selected redundancy threshold balances feature diversity against information loss. 
Larger windows offer little additional accuracy while increasing decision latency.
This represents the optimal configuration for feature selection, not the final end-to-end accuracy. Performance quickly plateaus as more features are added. We therefore set $N^{*}=8$, since the top 8 ranked features are sufficient to retain at least 99\% of the best performance across all five classification targets. 
Adding more features yields only marginal accuracy gains while increasing the cost of telemetry collection, feature extraction, and inference.

Table~\ref{tab:selected_metrics} summarises the eight selected feature families. Multiple selected features may belong to the same family, as telemetry can be collected from different devices or measurement variants. For example, GPU-related metrics may correspond to individual GPUs. These families correspond to 13 telemetry input features in the evaluation dataset. The selected features cover memory, GPU, and network subsystems and are used in all subsequent classification experiments.

\begin{table}[htbp]
  \centering
  \caption{Host-level metric classes selected through the feature-selection process.}
  \label{tab:selected_metrics}
  \begin{tabular}{ll}
    \toprule
    Subsystem & Feature family \\
    \midrule
    Memory  & Cache utilisation \\
    GPU     & Memory (used) \\
            & Utilisation \\
            & SM clock \\
            & Graphics clock \\
            & Video clock \\
    Network & InfiniBand receive (packet increment) \\
            & TCP activity (connection counts) \\
    \bottomrule
  \end{tabular}
\end{table}

\textbf{Classification models.}
We compare ETs~\cite{10.1007/s10994-006-6226-1}, Gaussian Processes (GPs)~\cite{Rasmussen2004}, Long Short-Term Memory (LSTM)~\cite{hochreiter1997long}, Transformer networks~\cite{vaswani2017attention}, and Conformer networks~\cite{gulati2020conformerconvolutionaugmentedtransformerspeech}, under identical preprocessing and cross-validation settings.
These models represent complementary learning paradigms, including tree ensembles, probabilistic sequence modelling, recurrent neural networks, and transformer-based architectures. 
Detailed model architectures, hyperparameters, and training procedures are provided in Appendix~\ref{app:classifiers_implemetation}.

\section{Framework design}\label{sec:framework}

Section~\ref{sec:methodology} described how host-level telemetry is processed for workload classification during offline analysis and online deployment. Here, we explain how the host-level telemetry collection module and classification service are integrated into the compute-provider framework shown in Figure~\ref{fig:cls_framework}.

\subsection{Host-level telemetry collection}

Host-level telemetry is collected using Unveil~\cite{unveil}. Unveil operates outside VM and container boundaries and gathers non-confidential telemetry from hardware and operating-system interfaces. The resulting telemetry stream is used as the input to the classification service.

Each host typically contains multiple CPU cores and GPUs. A workload may execute on different CPU cores or GPUs over time. Therefore, telemetry is collected from all available devices. This ensures that the classification service observes the complete host-level behaviour of workloads.

\subsection{Classification service}\label{subsec:ClassificationService}

The classification service receives the host-level telemetry stream from monitored machines and predicts workload properties in real time. It predicts five workload properties: (1)~\emph{type} (LLM versus non-LLM), (2)~\emph{phase}, (3)~\emph{task}, (4)~\emph{model}, and (5)~combined \emph{model--task} category. These targets were selected to capture both governance-relevant workload properties and increasingly fine-grained workload semantics, as discussed in Section~\ref{sec:Motivation}.

\begin{figure}[htbp]
\centering
    \includegraphics[width=\linewidth]{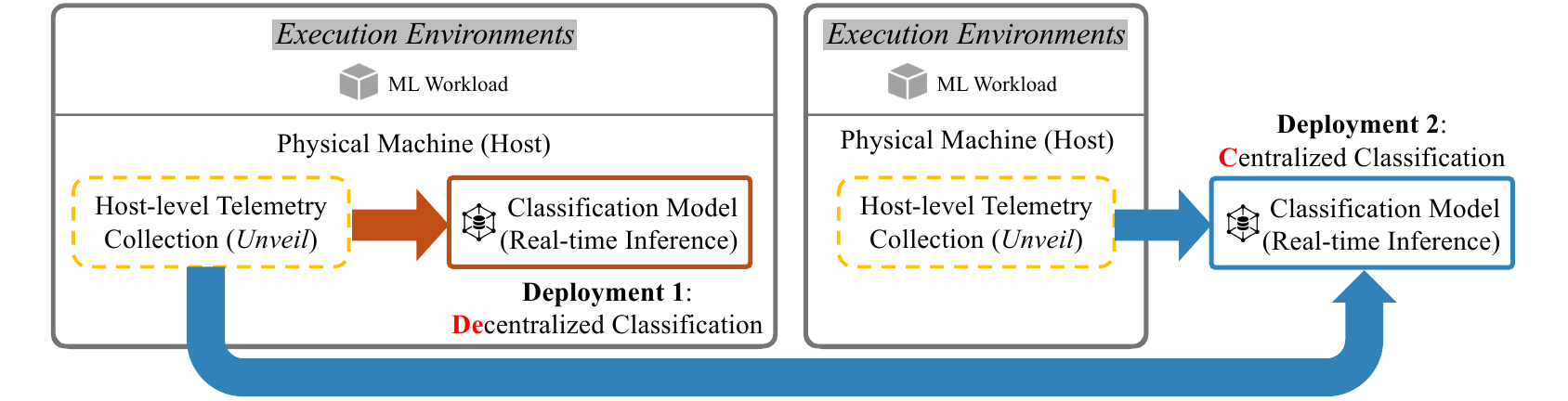}
\caption{Deployments for host-level ML workload classification.}
\label{fig:twodeployment}
\end{figure}

The service supports two deployment modes, as illustrated in Figure~\ref{fig:twodeployment}. In the decentralised mode, the classifier runs on each host. This minimises inference latency and avoids additional infrastructure. For data-parallel distributed workloads, host-level telemetry is largely homogeneous across nodes, so per-host classification remains consistent. However, for heterogeneous parallelism strategies such as pipeline or model parallelism, where different hosts execute different portions of the same workload, per-host telemetry signatures may diverge. Reconciling predictions across hosts then requires aggregating information from multiple nodes, which is precisely what the centralised mode provides.
In the centralised mode, telemetry from multiple hosts is forwarded to a dedicated analysis server, enabling cross-host correlation for workloads that span heterogeneous nodes. This also simplifies model management and provides cluster-wide observability. However, it introduces additional network transport overhead and depends on the availability and scalability of the central analysis server as the number of monitored hosts grows.

\section{Evaluation}

\subsection{Dataset}

Evaluating our classification framework requires two things: ground-truth information about workload identity, execution phase, model architecture, and task, and corresponding host-level telemetry.
We evaluate AIGENT using a public dataset that we previously collected and released~\cite{chen2025reveal_dataset}, with semantic labels for all monitored workloads.

The dataset contains approximately 150 host-level system metrics spanning CPU, GPU, memory, storage, and network activity.
It encompasses a diverse collection of ML workloads, including both LLM and non-LLM models. 
These workloads span four task types: text classification (Text Cls.), table question answering (Table QA), image classification (Image Cls.), and image segmentation (Image Seg.).
For non-LLM workloads, each task type includes both training and inference phases, whereas LLM workloads consist of fine-tuning and inference.

In total, the dataset covers 14 models and 22 model--task combinations. 
These models span several architecture families, including BART, BERT, ResNet, ViT, VGG, DeepSeek, Mistral, and LLaMA~\cite{chen2025reveal_dataset}.
The dataset represents approximately 62.5 hours of monitored execution. 
This enables a controlled evaluation of workload semantics inference, although production environments are likely to be more heterogeneous in workload composition and hardware configurations.

\textbf{Preprocessing and normalisation.}
Before classifier training and evaluation, we preprocess the raw telemetry to handle cumulative and non-releasing counters commonly observed in system-level monitoring data.
Many metrics in the dataset, such as storage I/O time in weighted milliseconds, context switches, and network bytes sent or received, are monotonically increasing counters rather than instantaneous rates.
Similarly, metrics such as cache usage or buffer occupancy may be released asynchronously and do not immediately reflect resource reclamation.
To prevent temporal leakage and avoid misleading correlations across adjacent windows, we apply first-order differencing within each sampling interval to convert these cumulative and slowly released metrics into per-interval deltas that accurately represent actual system activity.

\subsection{Experimental setup}

All classifiers use the same 13 selected telemetry features and are evaluated with five-fold cross-validation on the five targets described in Section~\ref{subsec:ClassificationService}.
ET is implemented with scikit-learn, and GP, LSTM, Transformer, and Conformer are implemented in PyTorch.

The ET baseline computes six summary statistics (minimum, maximum, mean, median, FFT energy, and linear trend slope) for each feature over the entire run, i.e., one complete execution of a workload from start to finish, yielding a 78-dimensional input vector.
We refer to these as run-level statistics.
Such run-level aggregation, however, requires knowledge of workload boundaries.
In our target deployment setting, workloads execute within VMs or containers, and their application-level start and end times are not directly observable to the host-side classifier.
Moreover, run-level statistics of GPU memory usage (e.g., its maximum or mean over a complete run) are largely determined by model size and therefore act as a static fingerprint of model identity.
A classifier relying on such aggregates may learn shortcut correlations between these features and workload labels rather than characteristics of workload execution, and such correlations need not hold across different batch sizes, numerical precisions, or hardware configurations.

We therefore evaluate GP and three sequence models (LSTM, Transformer, and Conformer) on short telemetry windows, which can be collected without knowing workload boundaries and require the classifier to infer workload semantics from temporal dynamics rather than summaries.
Each 1\,s window contains 10 samples collected at 10\,Hz, forming a $10 \times 13$ input matrix.
Implementation details of these classifiers are provided in Appendix~\ref{app:classifiers_implemetation}.

Inference latency is measured under CPU-only, single-thread execution.
Each timed call comprises the model's \texttt{forward()} and a softmax, bracketed by \texttt{time.perf\_counter()}, with the model in \texttt{eval()} mode and gradients disabled.
Each measurement includes a warm-up of 20 iterations, followed by 20{,}000 consecutive timed inference iterations.
Details of the hardware and software environment are provided in Appendix~\ref{app:ExperimentEnvironment}.

\subsection{Classification performance}
\label{sec:Performance}
Table~\ref{tab:accuracy_by_target} lists the accuracy of all five classifiers.
For \emph{type} and \emph{phase}, every classifier reaches at least 95\%, and all except GP exceed 99\%.
On the fine-grained targets, ET falls to 87.85\% on \emph{task}, 71.11\% on \emph{model}, and 57.29\% on \emph{model--task}, and its results vary considerably between folds.
Run-level summaries are therefore enough to recognise broad workload categories but lose much of the detail needed to tell individual models apart.
GP has the lowest accuracy on the three coarser targets, yet it still beats ET on \emph{model} and \emph{model--task}, which shows that windowed telemetry is informative even for a non-sequential classifier.
LSTM, Transformer, and Conformer perform best on the fine-grained targets, staying above 99.5\% on \emph{task} and above 96.5\% on \emph{model} and \emph{model--task}.
Conformer is slightly ahead of the other two on all three.

\begin{table}[htbp]
    \centering
    \caption{Accuracy (\%) of five classification targets across five classifiers.
    Values are reported as mean $\pm$ standard deviation across five cross-validation folds.}
    \label{tab:accuracy_by_target}
\small\setlength{\tabcolsep}{3.5pt}
\begin{tabular}{@{}lccccc@{}}
        \toprule
        \textbf{Target} &
        \textbf{ET} &
        \textbf{GP} &
        \textbf{LSTM} &
        \textbf{Transformer} &
        \textbf{Conformer} \\
        \midrule
        Type (is LLM)
        & 99.69 $\pm$ 0.62
        & 98.38 $\pm$ 0.19
        & 99.83 $\pm$ 0.04
        & \textbf{99.85} $\pm$ 0.03
        & 99.84 $\pm$ 0.03 \\

        Phase
        & \textbf{99.85} $\pm$ 0.31
        & 95.11 $\pm$ 0.62
        & 99.03 $\pm$ 0.31
        & 99.11 $\pm$ 0.35
        & 99.18 $\pm$ 0.28 \\

        Task
        & 87.85 $\pm$ 5.39
        & 65.84 $\pm$ 3.13
        & 99.54 $\pm$ 0.10
        & 99.65 $\pm$ 0.09
        & \textbf{99.76} $\pm$ 0.05 \\

        Model
        & 71.11 $\pm$ 11.68
        & 85.25 $\pm$ 2.99
        & 96.76 $\pm$ 0.55
        & 97.39 $\pm$ 0.59
        & \textbf{97.61} $\pm$ 0.43 \\

        Model--task
        & 57.29 $\pm$ 16.41
        & 82.58 $\pm$ 4.38
        & 96.51 $\pm$ 0.31
        & 97.33 $\pm$ 0.25
        & \textbf{97.62} $\pm$ 0.43 \\
        \bottomrule
    \end{tabular}
\end{table}

\begin{figure}[htbp]
  \centering
  \includegraphics[width=\linewidth]{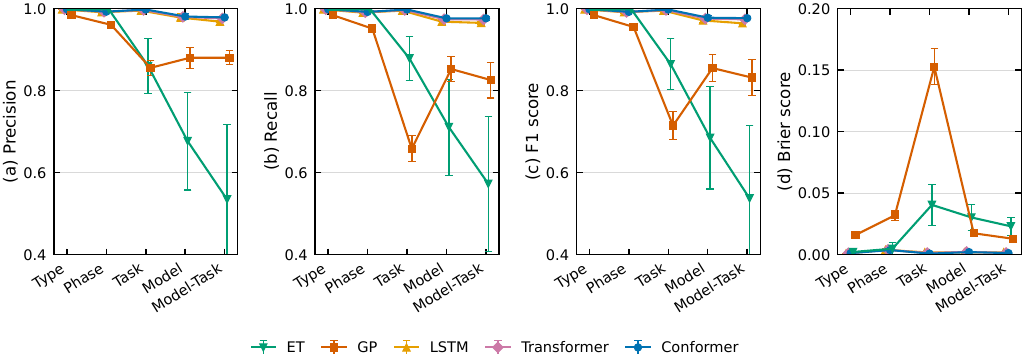}
  \caption{
  Comparison of classifiers across the five targets.
  }
  \label{fig:models_comparison_metrics_with_std}
\end{figure}

As shown in Figure~\ref{fig:models_comparison_metrics_with_std}, the run-level ET baseline achieves high F1 scores on \emph{type} and \emph{phase} (0.997 and 0.998), but its performance decreases considerably on \emph{task}, \emph{model}, and \emph{model--task} (0.864, 0.685, and 0.537). This indicates that run-level statistical summaries are sufficient to distinguish broad workload properties but are less effective at preserving information needed for fine-grained classification. In contrast, LSTM, Transformer, and Conformer achieve consistently high precision, recall, and F1 scores across all five classification targets. These results suggest that host-level telemetry contains sufficient information to distinguish workload characteristics without requiring complete execution traces. Performance decreases slightly for the more fine-grained \emph{model} and \emph{model--task} targets, where Conformer achieves the highest F1 scores of 0.978 and 0.977, respectively. This reduction is expected, as distinguishing individual models and model--task combinations requires more information than identifying broader workload categories. 

GP performs below the sequence models in precision, recall, and F1 across all five targets. On \emph{type}, \emph{phase}, and \emph{task}, it also underperforms ET. For instance, its recall on \emph{type} is 0.984 $\pm$ 0.002, compared with approximately 0.998 for the sequence models, while its recall on \emph{task} is only 0.658 $\pm$ 0.031. However, GP outperforms ET on the fine-grained targets, achieving F1 scores of 0.855 versus 0.685 for \emph{model} and 0.832 versus 0.537 for \emph{model--task}. These results suggest that the window-based representation provides useful discriminative information even without deep sequence modelling, although the neural sequence models exploit this information more effectively.

Beyond classification performance, the sequence models also achieve the lowest Brier scores across all targets (Figure~\ref{fig:models_comparison_metrics_with_std}(d)). Taken together, the results support window-based sequence classification as a promising approach to non-invasive workload identification, while the marginal performance differences among LSTM, Transformer, and Conformer suggest that model complexity and inference overhead should also be considered when selecting a classifier for deployment.

\subsection{Deployment overhead}

We evaluate the model size and CPU-based inference latency of four classifiers (GP, LSTM, Transformer, and Conformer) selected based on their classification performance across five targets.
Each classifier processes a $10 \times 13$ telemetry window (10 time steps $\times$ 13 features), corresponding to 1\,s of observations sampled at 10\,Hz. 
Inference is performed on a single CPU core without GPU acceleration, under the environment described in Appendix~\ref{appsubsec:LatencyMeasurementEnvironment}.

\begin{table}[htbp]
\centering
\caption{Model size and CPU-based inference latency. Ranges span the five classification targets. FP32 parameter storage is approximate. GP latency excludes the precomputed Cholesky factorisation.}
\label{tab:deployment_overhead}
\begin{tabular}{lcccc}
\toprule
 & & \textbf{Memory} & \multicolumn{2}{c}{\textbf{Latency (ms)}} \\
\cmidrule(lr){3-3}\cmidrule(lr){4-5}
\textbf{Architecture} & \textbf{Parameters (k)} & \textbf{FP32 (MB)} & \textbf{Mean} & \textbf{p95} \\
\midrule
GP          & 0.4--4.3      & 0.002--0.017 & 0.072--0.292 & 0.078--0.352 \\
LSTM        & 25.8--26.2    & 0.103--0.105 & 0.352--0.367 & 0.367--0.382 \\
Transformer & 166.4--167.1  & 0.67         & 0.482--0.517 & 0.498--0.537 \\
Conformer   & 305.4--306.1  & 1.22         & 1.416--1.467 & 1.436--1.488 \\
\bottomrule
\end{tabular}
\end{table}

As shown in Table~\ref{tab:deployment_overhead}, mean inference latency varies relatively little across classification targets within each neural architecture.
All five targets use the same input shape and backbone configuration, with only the classification output layer changing according to the number of classes.
In contrast, GP maintains separate class-conditional models, resulting in larger aggregate parameter counts and higher inference latency for targets with more classes.

Across architectures, inference latency does not scale proportionally with parameter count.
Transformer has approximately 6.4 times as many parameters as LSTM but only 1.3--1.5 times its mean latency.
GP achieves the lowest mean inference latency (0.072--0.292\,ms), followed by LSTM (0.352--0.367\,ms), Transformer (0.482--0.517\,ms), and Conformer (1.416--1.467\,ms).
Even the highest measured p95 latency (1.488\,ms) is substantially below the 1\,s observation window, indicating that inference is unlikely to be the limiting factor for online classification under the evaluated conditions.

These measurements cover inference on an already collected telemetry window and exclude window collection and telemetry transport.
For GP, the reported latency also excludes Cholesky factorisation, which is precomputed and cached before inference.
The results therefore characterise the CPU inference component rather than end-to-end classification latency.
The measurements apply to either deployment mode under the same compute configuration; centralised deployment additionally incurs network-dependent telemetry transport latency.

\subsection{Confusion analysis}

To further investigate classification errors, we examine the confusion matrices across the five classification targets.
As shown in Table~\ref{tab:accuracy_by_target}, classification performance generally decreases from coarse-grained to fine-grained targets.
This may be partly attributed to similarities in compute, memory, and communication patterns among workloads, which make certain classes more difficult to distinguish using host-level telemetry.
The confusion matrices reveal how these errors are distributed across different workload categories.

At the \emph{type} level, LLM and non-LLM workloads achieve recalls of 99.8\% and 99.9\%, with very limited confusion between the two categories (see Appendix~\ref{app:CM_figure}).
This indicates that their host-level telemetry patterns are highly distinguishable, allowing the classifier to reliably identify broad workload types despite variations in model architectures and execution characteristics.

At the \emph{phase} level, fine-tuning and training achieve recalls of 97.7\% and 99.9\%.
Inference is more difficult to identify, with a recall of 93.0\%.
In particular, 3.6\% of inference samples are classified as fine-tuning and 3.3\% as training, while 2.1\% of fine-tuning samples are classified as inference (see Appendix~\ref{app:CM_figure}).
These errors suggest that some inference workloads exhibit host-level telemetry patterns similar to those observed during training-related phases.

At the \emph{task} level, Image Cls. and Text Cls. both achieve precision and recall above 98\%.
Image Seg. is the most difficult task to distinguish among the four evaluated categories, with 95.4\% precision and 91.8\% recall.
Its largest error occurs when 5.8\% of Image Seg. samples are classified as Text Cls., while a further 2.5\% are classified as Image Cls.
The latter confusion may arise from similarities in backbone architectures and GPU execution patterns between image classification and segmentation workloads.
Table QA achieves 99.0\% recall, with 0.6\% of its samples classified as Text Cls., potentially reflecting similarities in the underlying language-model architectures.

At the \emph{model} level, most architectures achieve high recall, while confusion is more pronounced among several language models (see Appendix~\ref{app:CM_figure}).
Specifically, 7.1\% of LLaMA samples and 7.3\% of Mistral samples are classified as DeepSeek, while 3.4\% of Mistral samples are classified as LLaMA.
All three are decoder-only Transformer language models, so it is not surprising that the remaining errors at this level occur among them.

\begin{figure}[htbp]
  \centering
  \includegraphics[width=\linewidth]{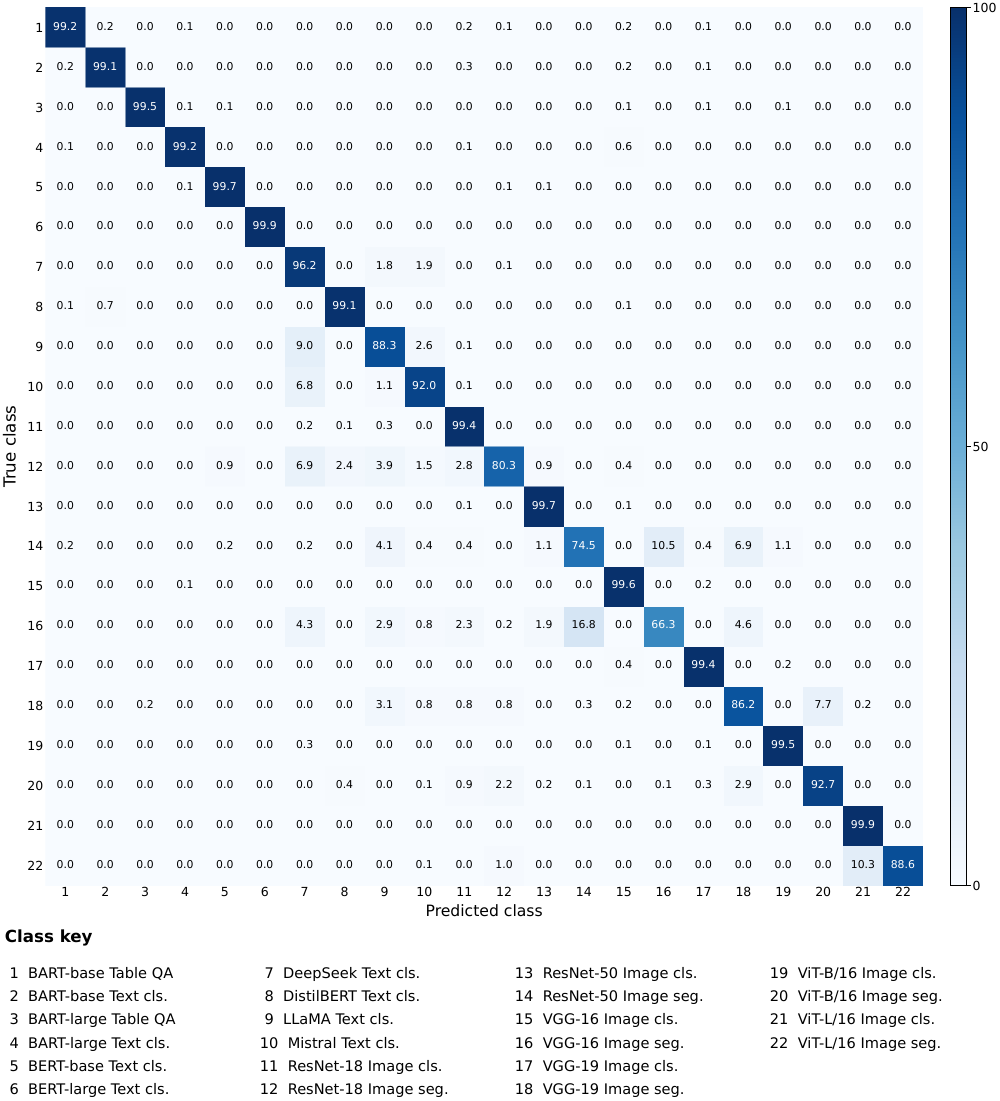}
  \caption{Confusion matrix of the Conformer classifier for model--task combination classification.}
  \label{fig:cmall-d}
\end{figure}

At the combined \emph{model--task} level, Figure~\ref{fig:cmall-d} shows that errors are concentrated in a subset of workload classes, particularly image segmentation.
For example, 16.8\% of VGG-16 Image Seg. samples are classified as ResNet-50 Image Seg., while 10.5\% of ResNet-50 Image Seg. samples are classified as VGG-16 Image Seg.
Additional confusion occurs between VGG-19 Image Seg. and ViT-B/16 Image Seg. (7.7\%), and between ResNet-50 Image Seg. and VGG-19 Image Seg. (6.9\%).
Confusion also occurs between different tasks using the same model architecture.
In particular, 10.3\% of ViT-L/16 Image Seg. samples are classified as ViT-L/16 Image Cls.
These workloads share the same backbone architecture but differ in their task-specific processing, suggesting that shared computational characteristics may obscure differences between classification and segmentation.

Overall, the confusion matrices show that errors are not uniformly distributed across workloads.
Coarse-grained categories are distinguished reliably, and the remaining errors in fine-grained classification are confined to a small number of closely related language models and image segmentation workloads.
In the \emph{model--task} confusion matrix (Figure~\ref{fig:cmall-d}), 13 of the 22 classes exceed 99\% recall, 16 exceed 90\%, and the majority of samples are classified correctly for every class.
Host-level telemetry is therefore sufficiently distinctive to separate the large majority of workload classes, including different models performing the same task.

\subsection{Ablation analysis}\label{sec:ablation}

To assess the contribution of the selected telemetry features, we conduct a leave-one-family-out ablation study using the Conformer.
Each ablated model is retrained and evaluated using the same five-fold group-based cross-validation protocol as the full-feature model.
Table~\ref{tab:conformer_ablation} reports the change in weighted $F_1$ relative to the complete selected feature set.

\begin{table}[htbp]
    \centering
    \caption{Feature-family ablation results for the Conformer under five-fold cross-validation. The baseline row reports weighted \(F_1\) (\%); subsequent rows show the change in percentage points after removing one selected feature family.}
    \label{tab:conformer_ablation}
    \small\setlength{\tabcolsep}{3.5pt}
\begin{tabular}{@{}lccccc@{}}
        \toprule
        Feature family removed &
        \emph{Type} &
        \emph{Phase} &
        \emph{Task} &
        \emph{Model} &
        \emph{Model--task} \\
        \midrule
        Complete selected set (\%)
        & 99.83 & 99.20 & 99.76 & 97.76 & 97.65 \\
        \midrule
        GPU memory
        & 0.00 & \textbf{-0.23} & \textbf{-0.32} & \textbf{-3.80} & \textbf{-4.22} \\

        InfiniBand receive
        & 0.02 & \textbf{-0.03} & \textbf{-0.06} & \textbf{-0.22} & \textbf{-0.35} \\

        Cache utilisation
        & 0.01 & \textbf{-0.17} & \textbf{-0.06} & \textbf{-0.16} & \textbf{-0.31} \\

        TCP activity
        & \textbf{-0.03} & \textbf{-0.20} & \textbf{-0.12} & \textbf{-0.51} & \textbf{-0.24} \\

        GPU utilisation
        & 0.02 & \textbf{-0.08} & \textbf{-0.06} & \textbf{-0.32} & \textbf{-0.14} \\

        GPU video clock
        & 0.00 & \textbf{-0.05} & \textbf{-0.03} & 0.01 & \textbf{-0.09} \\

        GPU graphics clock
        & 0.02 & \textbf{-0.03} & \textbf{-0.07} & \textbf{-0.06} & \textbf{-0.14} \\

        GPU SM clock
        & 0.01 & 0.02 & \textbf{-0.05} & \textbf{-0.20} & 0.04 \\
        \bottomrule
    \end{tabular}
\end{table}

For the coarse-grained \emph{type} classification, the effect of removing any single family is negligible, with changes ranging from -0.03 to +0.02 percentage points. For \emph{phase} classification, GPU memory and TCP activity produce the largest reductions in weighted \(F_1\), at 0.23 and 0.20 percentage points, respectively, followed by cache utilisation at 0.17 points. Removing GPU clock families causes minor changes. This stability suggests that the selected telemetry provides complementary and overlapping information, allowing the retrained classifier to maintain high classification performance using the remaining features. 

GPU memory usage makes the strongest individual contribution to fine-grained classification among the eight evaluated feature families. Its removal reduces weighted \(F_1\) by 0.32 percentage points for \emph{task}, 3.80 points for \emph{model}, and 4.22 points for \emph{model--task}. The memory footprint therefore provides a particularly distinctive signature of model architecture and workload configuration. Other feature families provide additional, potentially complementary information.

\subsection{Scalability with sample size}\label{subsec:Scalability}
\begin{figure}[htbp]
  \centering
  \includegraphics[width=\textwidth]{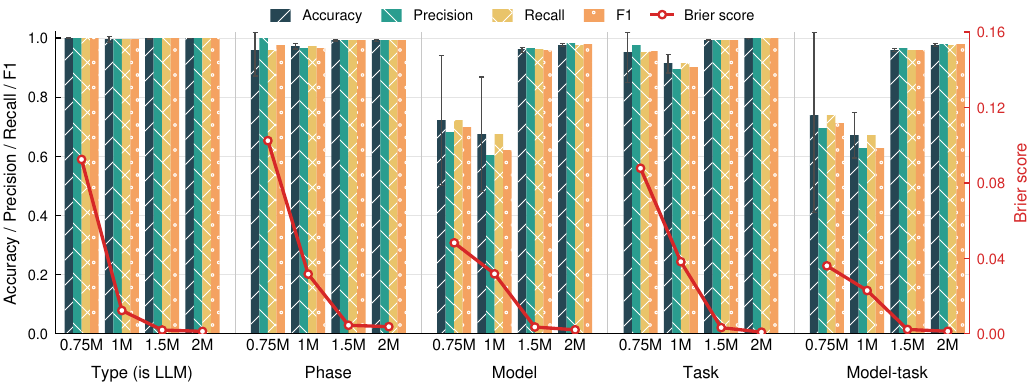}
  \caption{Conformer performance on five targets as the number of training windows increases.}
  \label{fig:conformer-scaling}
\end{figure}

To investigate how training data size affects classification performance, we train the Conformer classifier with increasing numbers of sampled windows.
As shown in Figure~\ref{fig:conformer-scaling}, classification performance generally improves as the number of sampled windows increases, particularly for fine-grained targets.

At 0.75M windows (approximately 21 hours), the Conformer already achieves high accuracy for the coarse-grained targets, reaching 1.00, 0.96, and 0.95 for \emph{type}, \emph{phase}, and \emph{task}. However, \emph{model} and \emph{model--task} classification remain more challenging, with accuracies of 0.72 and 0.74. Performance at this scale also exhibits substantial variability, particularly for the fine-grained targets, whose accuracy standard deviations reach 0.22 and 0.33.
At 1M windows (approximately 28 hours), \emph{type} and \emph{phase} maintain accuracies above 0.97, while \emph{task} reaches 0.91. The fine-grained targets remain less stable, with both \emph{model} and \emph{model--task} achieving 0.67 accuracy.
With 1.5M windows, \emph{model} and \emph{model--task} accuracy rises to 0.96.
At 2M windows (approximately 56 hours), accuracy exceeds 0.99 for \emph{type}, \emph{phase}, and \emph{task}, and 0.97 for \emph{model} and \emph{model--task}, with fold-to-fold standard deviations below 0.005. The Brier scores also decrease with increasing data volume, reaching at most 0.004 across all targets at 2M windows. These results suggest that more training data improves both fine-grained classification performance and the consistency of predictions across folds.

\subsection{Generalisation to unseen ML workloads}

We evaluate generalisation using a strict leave-one-workload-out (LOWO) protocol.
A workload is defined by its model, task, and dataset configuration.
In each LOWO run, all telemetry samples associated with one workload are removed before data preprocessing and model training.
The excluded workload is then used exclusively as the test set.

The evaluation uses the same input representation and model configuration as the main Conformer experiment.
Compared with the full-data results, the weighted F1 score decreases from 99.83\% to 99.71\% for LLM versus non-LLM classification and from 99.20\% to 98.94\% for \emph{phase} classification, and from 97.76\% to 90.93\% for \emph{model} recognition.
The drop is expected when the classifier sees telemetry from a new type of model.
These findings show that coarse workload properties generalise well to unseen workloads.

\subsection{Workload-aware scheduling benefits}

The workload information inferred by AIGENT can guide workload placement decisions. Here, we evaluate the performance benefit of a simple classification-guided placement policy.

The policy requires a knowledge base that records execution times on each candidate host type for workload categories defined by model--task combinations. These records associate each category with its preferred host type, namely the one with the shortest measured execution time. When a new job arrives, it initially runs on an available host while AIGENT collects a short telemetry window and identifies its workload category. The scheduler can then retrieve the corresponding placement preference and migrate the job to the fastest host type.

Constructing this knowledge base does not necessarily require complete workload executions. Training repeats optimisation steps, while inference repeats model computations across requests or batches. Short execution segments can therefore be used to estimate overall workload performance. Prior work has exploited this repetitive structure to reduce profiling costs; for example, Gavel estimates throughput using short profiling runs~\cite{narayanan2020gavel}. This approach is particularly useful for large language models, whose full training can be prohibitively expensive to repeat for profiling. For example, DeepSeek-V3 required 2.788 million H800 GPU-hours for its full training~\cite{deepseek2024v3}.

Existing schedulers require application-level access or integration: Gavel requires modifications to user code~\cite{narayanan2020gavel}, while SchedMate analyses source code and runtime logs~\cite{wang2025schedmate}. AIGENT infers workload categories from host-level telemetry outside the VM or container, allowing the scheduler to associate a job with an existing performance profile without such access.

We emulate a four-host GPU cluster. Each host has two NVIDIA V100 GPUs and identical memory and storage configurations. To emulate heterogeneous resource-performance profiles, two hosts are configured with the \emph{powersave} CPU governor, representing balanced hosts, while the other two use the \emph{performance} governor, representing compute-optimised hosts. Although the performance-governor hosts are generally faster for compute-intensive workloads, some workloads execute faster on the balanced hosts, resulting in workload-dependent placement preferences.

\begin{figure}[htbp]
    \centering
    \includegraphics[width=\linewidth]{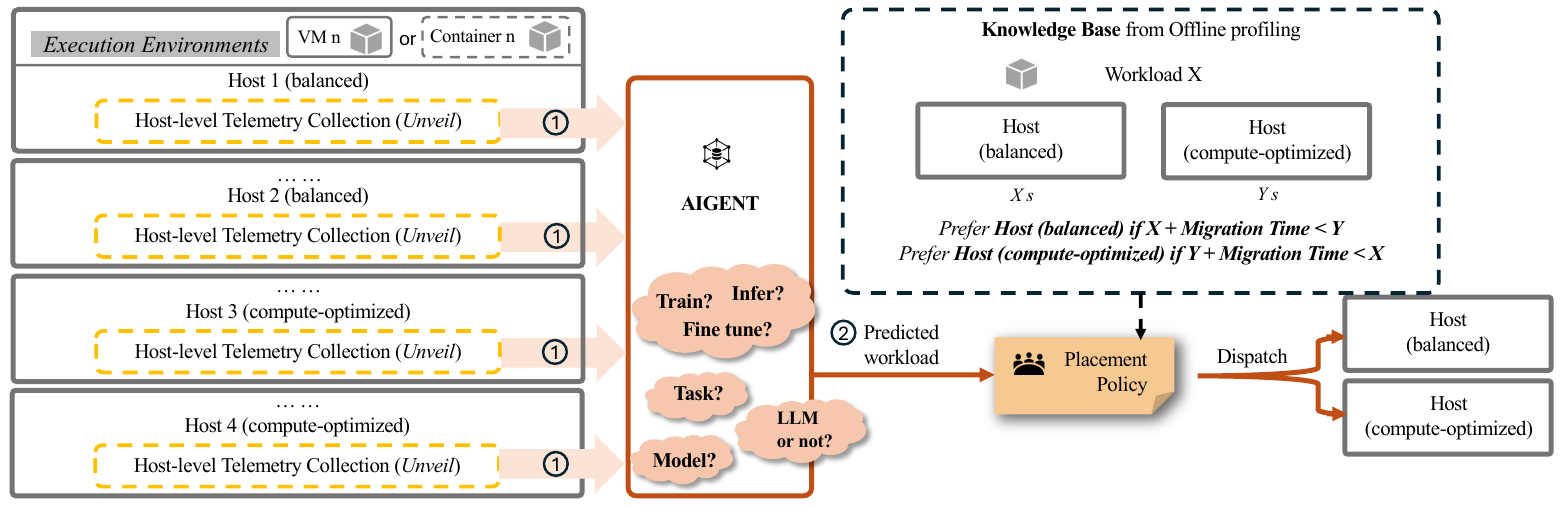}
    \caption{Classification-guided workload placement.}
    \label{fig:scheduling_workflow}
\end{figure}

As illustrated in Figure~\ref{fig:scheduling_workflow}, we construct the knowledge base by executing each evaluated workload on both host types and recording the type with the shorter execution time. During the placement evaluation, AIGENT predicts the workload category, and the policy selects the corresponding preferred host type recorded in the knowledge base.

We compare this policy with uniform random placement, measuring per-workload execution time and aggregate execution time across jobs. Classification-guided placement reduces aggregate execution time by 3.59\% relative to the average random placement. This result demonstrates that workload classification can support beneficial placement decisions through a simple lookup-based policy. The evaluation measures the benefit of host selection; the end-to-end benefit of migration additionally depends on the migration overheads.
This improvement is achieved using only lightweight workload classification and a simple placement policy, without hardware modifications, reinforcement learning, or queue optimisation.

\section{Discussion}

\subsection{Dataset representativeness}

An important question is whether the evaluation dataset adequately represents workloads encountered in practice.
Our evaluation uses a dataset containing 14 models and 22 model--task combinations collected from virtualised ML deployments on an HPC cluster rather than production cloud environments. Although the dataset does not capture the full diversity of operational cloud workloads, it includes representative scientific ML workloads spanning computer vision, natural language processing, and large language models.

The host-level telemetry used in this work is commonly available across both cloud and HPC infrastructures, suggesting that the proposed framework is not tied to a specific deployment platform. Furthermore, the unseen-workload evaluation demonstrates that the classifier generalises beyond the workloads observed during training. As new ML workloads emerge, the framework can be naturally extended through incremental profiling.

\subsection{Deployment considerations}

We next discuss how the proposed framework generalises across different deployment environments.

\subsubsection{Hardware portability}

Host-level telemetry signatures vary across hardware platforms, which can limit classifier transfer across processor or accelerator generations. For the evaluated workloads in the dataset~\cite{chen2025reveal_dataset}, mean GPU power on L40S is 1.4 times that on V100, while SM clock frequencies are 1.7 times as high. When the Conformer classifier trained on V100 is applied directly to L40S traces, workload type classification accuracy decreases from 99.84\% on V100 to 96.15\% on L40S. Classification accuracy drops slightly across platforms but remains useful.
Fine-tuning for the target hardware platform and automated adaptation strategies that further improve classification performance remain future work.

\subsubsection{VMs versus containers}

The proposed framework relies exclusively on host-level telemetry and is therefore largely independent of whether workloads execute inside virtual machines or containers. Containerised environments may provide additional host-visible signals that could further improve classification accuracy. However, the results presented here show that high classification accuracy can also be achieved without relying on container-specific information.

\subsubsection{Infrastructure scalability}

The number of host-visible metrics scales approximately linearly with hardware parallelism, driven primarily by per-GPU measurements. For example, a production-scale AI server such as NVIDIA DGX H100 uses 2~$\times$~Intel Xeon 8480C CPUs with 56 cores each and 8 NVIDIA H100 GPUs. At this scale, the total metric dimension remains 43, enabling lightweight data collection and real-time inference.

Meanwhile, the per-host scalability is independent of overall cluster size. 
At 40\% model FLOP utilisation, 1,000 to 2,000 H100 GPUs (approximately 125--250 DGX H100-class nodes) can reach $10^{25}$~FLOP, the EU AI Act threshold for presumed systemic risk~\cite{EUAIAct2024}, in about 5 to 10 months of continuous training.
In decentralised deployment, each host performs inference locally, so scaling does not increase the per-host metric dimension or inference cost. In centralised deployment, the aggregate telemetry volume scales with the number of hosts, and such a cluster would forward on the order of tens of thousands of metric streams to the central analysis server, a scale that may require additional aggregation or sampling strategies to sustain real-time observability.

In our prototype, Conformer inference takes approximately 1.5\,ms on a single CPU thread, demonstrating that workload classification can be integrated into existing scheduling and monitoring systems with minimal overhead. 

\subsection{Privacy and trust boundaries}

The proposed framework relies exclusively on host-level telemetry that is already available to infrastructure operators. It does not access tenant code, data, model parameters, or other information inside virtual machines or containers, preserving existing isolation boundaries. As a result, the framework provides a practical and privacy-preserving foundation for workload verification and regulatory accounting.

\subsection{Assumptions and robustness}

Our evaluation assumes that a single ML workload occupies each monitored host. In multi-tenant environments, telemetry generated by multiple workloads may overlap, potentially reducing classification accuracy. However, many large-scale ML workloads are deployed on dedicated resources because of their performance and isolation requirements, making this a realistic operating point for an important class of cloud and HPC deployments.

Tenants cannot directly manipulate host-level telemetry, but they can influence observable system behaviour through workload execution. Deliberately altering telemetry signatures is therefore possible, although such changes are likely to incur additional resource overhead that is payable by the user attempting the manipulation, providing a natural economic disincentive against evasion. Evaluating the effectiveness of such adversarial strategies remains future work.

The proposed framework is intended to provide evidence about workload properties rather than definitive proof. Its outputs are therefore best used to support auditing and compliance decisions alongside other operational information when high-assurance decisions are required.

\subsection{Sustainability and energy efficiency}

Telemetry-based workload classification may also provide indirect sustainability benefits. In our scheduling study, a simple classification-aware policy reduces aggregate execution time by 3.59\% compared with the average random placement strategy. Although modest, this improvement is achieved without modifying hardware, queueing policies, or user behaviour, suggesting that workload awareness may contribute to more efficient resource utilisation.

\subsection{Limitations and future work}

Although the proposed framework demonstrates strong performance across multiple evaluation settings, several limitations remain.
First, the current evaluation focuses primarily on single-workload environments. Extending the framework to concurrent multi-tenant settings will require methods for separating telemetry generated by multiple workloads.
Second, the study considers a fixed set of model families. Although the unseen-workload evaluation demonstrates encouraging generalisation, future work should investigate adaptation to larger collections of models and rapidly evolving architectures.
Third, robustness against intentional evasion remains an open question. Understanding the effectiveness and cost of adversarial strategies designed to alter telemetry signatures warrants further investigation.
Finally, the current evaluation focuses exclusively on ML workloads. GPU-intensive non-ML applications are outside the scope of this work because they are not the target of current AI governance frameworks. Nevertheless, evaluating whether such workloads can be reliably distinguished from ML workloads remains an interesting direction for future work.

\section{Conclusion}

Emerging AI governance frameworks increasingly require infrastructure providers to verify machine learning workloads, particularly as scientific ML workloads become more prevalent on shared cloud and HPC infrastructures. This work demonstrates that governance-relevant workload properties can be inferred non-invasively from host-level telemetry outside virtual machines and containers.

We presented a framework for classifying virtualised ML workloads using only host-visible telemetry. The proposed approach achieves up to 99.84\% accuracy for workload type classification and 97.62\% accuracy for fine-grained model--task classification while maintaining real-time performance. We further showed that the same classification capability can support workload-aware placement across hosts with different performance characteristics, reducing aggregate execution time by 3.59\% through a simple classification-guided placement policy.

These findings show that host-level telemetry can support semantic characterisation of ML and scientific computing workloads beyond conventional resource monitoring. By linking observable execution patterns to workload properties, AIGENT provides a basis for supporting AI governance and workload-aware resource management while respecting virtualisation boundaries. 

\section*{Data availability}
The data that support the findings of this study are openly available in the Reveal hardware telemetry dataset at the following DOI: \url{https://doi.org/10.5281/zenodo.17470313}~\cite{chen2025reveal_dataset}. Code and configuration files will be made publicly available upon acceptance.

\begin{ack}
This work was partly funded by ARIA (NACB-PR01-P04) and the Oxford Martin
AI Governance Initiative. O.B. was supported by EPSRC AIMS CDT (EP/S024050/1) and a stipend from Google DeepMind.
\end{ack}

\begingroup
\small
\setlength{\bibsep}{2pt plus 0.5pt minus 0.5pt}
\bibliographystyle{unsrtnat}
\bibliography{new}

@article{ashmore2021,
  author    = {Ashmore, Rob and Calinescu, Radu and Paterson, Colin},
  title     = {Assuring the Machine Learning Lifecycle: Desiderata, Methods, and Challenges},
  journal   = {ACM Computing Surveys},
  year      = {2021},
  volume    = {54},
  number    = {5},
  pages     = {1--39},
  eid       = {111},
  publisher = {Association for Computing Machinery},
  doi       = {10.1145/3453444},
  url       = {https://doi.org/10.1145/3453444},
}

@article{kempkes2026,
  author    = {Kempkes, Marie and Spiegelberg, Jakob and van Nieuwenburg, Evert and Dunjko, Vedran},
  title     = {Detecting underdetermination in parameterized quantum circuits},
  journal   = {Machine Learning: Science and Technology},
  year      = {2026},
  month     = jan,
  volume    = {7},
  number    = {1},
  pages     = {015010},
  publisher = {IOP Publishing},
  doi       = {10.1088/2632-2153/ae304e},
  url       = {https://doi.org/10.1088/2632-2153/ae304e},
}

@misc{EUAIAct2024,
  title        = {Regulation ({EU}) 2024/1689 of the {European Parliament} and of the {Council} of 13 {June} 2024 laying down harmonised rules on artificial intelligence ({Artificial Intelligence Act})},
  author       = {{European Parliament and Council of the European Union}},
  year         = {2024},
  url          = {https://eur-lex.europa.eu/eli/reg/2024/1689/oj/eng},
  note         = {{Official Journal of the European Union}, L, 2024/1689, 12 July 2024; CELEX:32024R1689},
}

@misc{eo_ai_2023,
  title        = {Executive {Order} 14110: Safe, Secure, and Trustworthy Development and Use of Artificial Intelligence},
  author       = {{Executive Office of the President}},
  year         = {2023},
  month        = nov,
  url          = {https://www.federalregister.gov/documents/2023/11/01/2023-24283/safe-secure-and-trustworthy-development-and-use-of-artificial-intelligence},
  note         = {{Executive Order} of 30 October 2023; published in the Federal Register on 1 November 2023, 88 FR 75191},
}

@misc{SB53,
  title        = {{SB 53}: Artificial intelligence models: large developers},
  author       = {{California Senate}},
  year         = {2025},
  url          = {https://leginfo.legislature.ca.gov/faces/billTextClient.xhtml?bill_id=202520260SB53},
  note         = {{Chapter 138}, Statutes of 2025; approved 29 September 2025. Transparency in Frontier Artificial Intelligence Act},
}

@misc{RAISE,
  title        = {Senate Bill {S6953B}: Responsible {AI} Safety and Education Act ({RAISE Act})},
  author       = {{The New York State Senate}},
  year         = {2025},
  url          = {https://www.nysenate.gov/legislation/bills/2025/S6953/amendment/B},
}

@techreport{heim2024governing,
  title       = {Governing Through the Cloud: The Intermediary Role of Compute Providers in {AI} Regulation},
  author      = {Heim, Lennart and Fist, Tim and Egan, Janet and Huang, Sihao and Zekany, Stephen and Trager, Robert and Osborne, Michael A. and Zilberman, Noa},
  institution = {Oxford Martin AI Governance Initiative},
  type        = {White paper},
  year        = {2024},
  month       = mar,
  url         = {https://www.oxfordmartin.ox.ac.uk/publications/governing-through-the-cloud-the-intermediary-role-of-compute-providers-in-ai-regulation},
}

@misc{sastry2024computing,
  title         = {Computing Power and the Governance of Artificial Intelligence},
  author        = {Sastry, Girish and others},
  year          = {2024},
  eprint        = {2402.08797},
  archivePrefix = {arXiv},
  primaryClass  = {cs.CY},
  url           = {https://arxiv.org/abs/2402.08797},
}

@inproceedings{RahmanDetecting,
  title     = {Detecting Hidden {ML} Training With Zero-Overhead Telemetry},
  author    = {Rahman, Robi and Tajdari, Sabiha},
  booktitle = {Second Workshop on Technical AI Governance Research at the 43rd International Conference on Machine Learning},
  year      = {2026},
  note      = {{Poster}},
  url       = {https://arxiv.org/abs/2606.19262},
}

@inproceedings{presser2022realtime,
  author    = {Presser, Steven},
  booktitle = {2022 IEEE International Conference on Cluster Computing (CLUSTER), HPCMASPA Workshop},
  title     = {Towards Real-Time Classification of {HPC} Workloads via Out-of-band Telemetry},
  year      = {2022},
  pages     = {597--601},
  doi       = {10.1109/CLUSTER51413.2022.00078},
  url       = {https://doi.org/10.1109/CLUSTER51413.2022.00078},
  publisher = {IEEE},
}

@inproceedings{stefanini2019vmbehavior,
  author    = {Stefanini, Matteo and Lancellotti, Riccardo and Baraldi, Lorenzo and Calderara, Simone},
  title     = {A Deep-learning-based approach to {VM} behavior Identification in Cloud Systems},
  year      = {2019},
  publisher = {SCITEPRESS - Science and Technology Publications, Lda},
  url       = {https://doi.org/10.5220/0007708403080315},
  doi       = {10.5220/0007708403080315},
  booktitle = {Proceedings of the 9th International Conference on Cloud Computing and Services Science},
  pages     = {308--315},
  series    = {CLOSER 2019},
}

@inproceedings{rodriguezbahena2024cce,
  author    = {Rodriguez-Bahena, Victor and Pizano-Escalante, Luis and Longoria-Gandara, Omar},
  booktitle = {2024 21st International Conference on Electrical Engineering, Computing Science and Automatic Control (CCE)},
  title     = {Application of Machine Learning Techniques to Characterize {AI} Benchmarks Using Hardware Events},
  year      = {2024},
  pages     = {1--5},
  doi       = {10.1109/CCE62852.2024.10770888},
  url       = {https://doi.org/10.1109/CCE62852.2024.10770888},
  publisher = {IEEE},
}

@inproceedings{Tang_2022,
  title     = {The {MIT Supercloud} Workload Classification Challenge},
  url       = {https://doi.org/10.1109/IPDPSW55747.2022.00122},
  doi       = {10.1109/IPDPSW55747.2022.00122},
  booktitle = {2022 IEEE International Parallel and Distributed Processing Symposium Workshops (IPDPSW)},
  publisher = {IEEE},
  author    = {Tang, Benny J. and others},
  year      = {2022},
  month     = may,
  pages = {708--714},
}

@article{Mishra,
  author    = {Mishra, Asit K. and Hellerstein, Joseph L. and Cirne, Walfredo and Das, Chita R.},
  title     = {Towards characterizing cloud backend workloads: insights from {Google} compute clusters},
  year      = {2010},
  volume    = {37},
  number    = {4},
  url       = {https://doi.org/10.1145/1773394.1773400},
  doi       = {10.1145/1773394.1773400},
  journal   = {SIGMETRICS Perform. Eval. Rev.},
  month     = mar,
  pages     = {34--41},
}

@inproceedings{ShishiraWorkload,
  author    = {Shishira, S. R. and Kandasamy, A. and Chandrasekaran, K.},
  title     = {Workload Characterization: Survey of Current Approaches and Research Challenges},
  year      = {2017},
  publisher = {Association for Computing Machinery},
  url       = {https://doi.org/10.1145/3154979.3155003},
  doi       = {10.1145/3154979.3155003},
  booktitle = {Proceedings of the 7th International Conference on Computer and Communication Technology},
  pages     = {151--156},
  location  = {Allahabad, India},
  series    = {ICCCT-2017},
}

@inproceedings{10.1145/3412841.3442068,
  author = {Bhagtya, Paras and Raghavan, S. and Chandrasekaran, K. and {Usha D.}},
  title     = {Workload classification in multi-{VM} cloud environment using deep neural network model},
  year      = {2021},
  publisher = {Association for Computing Machinery},
  url       = {https://doi.org/10.1145/3412841.3442068},
  doi       = {10.1145/3412841.3442068},
  booktitle = {Proceedings of the 36th Annual ACM Symposium on Applied Computing},
  pages     = {79--82},
  location  = {Virtual Event, Republic of Korea},
  series    = {SAC '21},
}

@article{https://doi.org/10.1002/cpe.7720,
  author  = {Alidoost Alanagh, Yoosef and Firouzi, Mojtaba and Rasouli Kenari, Abdolreza and Shamsi, Mahboubeh},
  title   = {Introducing an adaptive model for auto-scaling cloud computing based on workload classification},
  journal = {Concurrency and Computation: Practice and Experience},
  volume  = {35},
  number  = {22},
  pages   = {e7720},
  doi     = {10.1002/cpe.7720},
  url     = {https://doi.org/10.1002/cpe.7720},
  year    = {2023},
}

@misc{cac_generative_ai_2023,
  author = {{Cyberspace Administration of China} and others},
  title       = {Interim Measures for the Management of Generative Artificial Intelligence Services},
  year        = {2023},
  month       = jul,
  url         = {https://www.cac.gov.cn/2023-07/13/c_1690898327029107.htm},
  note        = {{Jointly issued} by seven departments; published 13 July 2023; effective 15 August 2023. Unofficial English translation: \url{https://www.chinalawtranslate.com/en/generative-ai-interim/}},
}

@article{10.1007/s10994-006-6226-1,
  author  = {Geurts, Pierre and Ernst, Damien and Wehenkel, Louis},
  title   = {Extremely randomized trees},
  year    = {2006},
  volume  = {63},
  number  = {1},
  url     = {https://doi.org/10.1007/s10994-006-6226-1},
  doi     = {10.1007/s10994-006-6226-1},
  journal = {Mach. Learn.},
  month   = apr,
  pages   = {3--42},
}

@incollection{Rasmussen2004,
  author    = {Rasmussen, Carl Edward},
  editor    = {Bousquet, Olivier and von Luxburg, Ulrike and R{\"a}tsch, Gunnar},
  title     = {Gaussian Processes in Machine Learning},
  booktitle = {Advanced Lectures on Machine Learning},
  year      = {2004},
  publisher = {Springer Berlin Heidelberg},
  address   = {Berlin, Heidelberg},
  pages     = {63--71},
  doi       = {10.1007/978-3-540-28650-9_4},
  url       = {https://doi.org/10.1007/978-3-540-28650-9_4},
  series = {Lecture Notes in Computer Science},
  volume = {3176},
}

@inproceedings{gulati2020conformerconvolutionaugmentedtransformerspeech,
  author = {Gulati, Anmol and others},
  title = {{Conformer}: Convolution-augmented {Transformer} for Speech Recognition},
  booktitle = {Interspeech 2020},
  year = {2020},
  pages = {5036--5040},
  publisher = {ISCA},
  doi = {10.21437/Interspeech.2020-3015},
  url = {https://doi.org/10.21437/Interspeech.2020-3015},
}

@misc{chen2025reveal_dataset,
  title     = {{Reveal}: Hardware Telemetry Dataset for Machine Learning Infrastructure Profiling and Anomaly Detection},
  author    = {Chen, Ziji and Chien, Steven W. D. and Qian, Peng and Zilberman, Noa},
  year      = {2025},
  publisher = {Zenodo},
  doi       = {10.5281/zenodo.17470313},
  url       = {https://doi.org/10.5281/zenodo.17470313},
  howpublished = {Zenodo dataset},
  note = {Also available at \url{https://huggingface.co/datasets/subsetchen/RevealTelemetryDatasetforMLInfraProfilingAnomalyDetection}},
}

@inproceedings{narayanan2020gavel,
  author    = {Narayanan, Deepak and Santhanam, Keshav and Kazhamiaka, Fiodar and Phanishayee, Amar and Zaharia, Matei},
  title     = {{Heterogeneity-Aware} Cluster Scheduling Policies for Deep Learning Workloads},
  booktitle = {14th USENIX Symposium on Operating Systems Design and Implementation (OSDI 20)},
  year      = {2020},
  pages     = {481--498},
  url       = {https://www.usenix.org/conference/osdi20/presentation/narayanan-deepak},
  publisher = {USENIX Association},
  month     = nov,
}

@misc{deepseek2024v3,
  author        = {{DeepSeek-AI}},
  title         = {{DeepSeek-V3} Technical Report},
  year          = {2024},
  eprint        = {2412.19437},
  archivePrefix = {arXiv},
  url           = {https://arxiv.org/abs/2412.19437},
}

@misc{wang2025schedmate,
  author        = {Wang, Zerui and Hu, Qinghao and Klimovic, Ana and Zhang, Tianwei and Wen, Yonggang and Sun, Peng and Lin, Dahua},
  title         = {Semantic-Aware Scheduling for {GPU} Clusters with Large Language Models},
  year          = {2025},
  eprint        = {2510.03334},
  archivePrefix = {arXiv},
  url           = {https://arxiv.org/abs/2510.03334},
}

@misc{epochai2025,
  author = {Rahman, Robi and Heindrich, Lovis
            and Owen, David and Emberson, Luke},
  title = {Over 30 {AI} models have been trained
           at the scale of {GPT-4}},
  year = {2025},
  url = {https://epoch.ai/data-insights/models-over-1e25-flop},
  note = {{Updated} June 6, 2025.
          Accessed October 20, 2026}
}

@inproceedings{unveil,
  author    = {Ziji Chen and Steven W. D. Chien and Peng Qian and Noa Zilberman},
  title     = {Seeing is Believing: The Case for Hardware-Centric Inefficiency Detection and Remediation},
  booktitle = {ACM Symposium on Cloud Computing Volume 2},
  series    = {SoCC '26 Vol. 2},
  year      = {2026},
  month     = nov,
  location  = {Singapore, Singapore},
  publisher = {Association for Computing Machinery},
  doi       = {10.1145/3828161.3857898},
  url       = {https://doi.org/10.1145/3828161.3857898},
}

@inproceedings{vaswani2017attention,
  author    = {Vaswani, Ashish and
               Shazeer, Noam and
               Parmar, Niki and
               Uszkoreit, Jakob and
               Jones, Llion and
               Gomez, Aidan N. and
               Kaiser, {\L}ukasz and
               Polosukhin, Illia},
  title     = {Attention Is All You Need},
  booktitle = {Advances in Neural Information Processing Systems},
  volume    = {30},
  year      = {2017},
  url       = {https://papers.nips.cc/paper_files/paper/2017/hash/3f5ee243547dee91fbd053c1c4a845aa-Abstract.html}
}

@article{hochreiter1997long,
  author  = {Hochreiter, Sepp and Schmidhuber, J{\"u}rgen},
  title   = {Long Short-Term Memory},
  journal = {Neural Computation},
  volume  = {9},
  number  = {8},
  pages   = {1735--1780},
  year    = {1997},
  doi     = {10.1162/neco.1997.9.8.1735},
  url     = {https://doi.org/10.1162/neco.1997.9.8.1735},
}

@misc{gartner2025,
  author = {{Gartner, Inc.}},
  title  = {Gartner Says Worldwide {IaaS} Public Cloud Services Market Grew 22.5\% in 2024},
  year   = {2025},
  note   = {Press release, 6 August 2025},
  url    = {https://www.gartner.com/en/newsroom/press-releases/2025-08-06-gartner-says-worldwide-iaas-public-cloud-services-market-grew-22-point-5-percent-in-2024}
}

@misc{KoreaAIBasicActDecree2026,
  author = {{Republic of Korea}},
  title  = {Enforcement Decree of the {AI Basic Act}, Article 24},
  year   = {2026},
  note   = {Presidential Decree No. 36580},
  url    = {https://law.go.kr/LSW/lsLinkCommonInfo.do?chrClsCd=010202&lsJoLnkSeq=1031818315}
}

@misc{BISRemoteCompute2026,
  author = {{Bureau of Industry and Security}},
  title  = {Addressing Remote Access to Advanced Semiconductors},
  year   = {2026},
  note   = {Federal Register, interim final rule, 19 November 2026},
  url    = {https://www.federalregister.gov/documents/2026/11/19/2026-23529/addressing-remote-access-to-advanced-semiconductors}
}

@misc{BISIaaSWithdrawal2025,
  author = {{Bureau of Industry and Security}},
  title  = {Taking Additional Steps to Address the National Emergency With Respect to Significant Malicious Cyber-Enabled Activities},
  year   = {2026},
  note   = {Unified Agenda, RIN 0694-AJ35. Proposed rule withdrawn on 16 December 2025},
  url    = {https://www.reginfo.gov/public/do/eAgendaViewRule?RIN=0694-AJ35&operation=OPERATION_PRINT_RULE&pubId=202510}
}

@misc{EUAIActGPAIGuidelines2025,
  author = {{European Commission}},
  title = {Guidelines on the Scope of Obligations for 
           Providers of General-Purpose {AI} Models 
           under the {AI Act}},
  year = {2025},
  month = jul,
  url = {https://digital-strategy.ec.europa.eu/en/library/guidelines-scope-obligations-providers-general-purpose-ai-models-under-ai-act}
}
\endgroup

\clearpage
\appendix

\section{Feature-selection grid search configuration}
\label{app:feature_grid}

This section summarises the hyperparameter search space used in the feature-importance calculation and feature-selection pipeline described in Section~\ref{sec:feature_grid_results}. 
The grid search jointly explores four main factors: the time-window length ($\Delta t$), the confidence level ($z$) used in one-sided filtering, 
the redundancy threshold ($\tau$) for correlation pruning, and the number of top-ranked features ($N$) retained for front-$N$ evaluation. 
Each configuration is evaluated on five classification targets, \emph{type}, \emph{phase}, \emph{model}, \emph{task}, and \emph{model–task}, with 10 repeated runs to estimate stability. 
The complete parameter ranges are listed in Table~\ref{tab:feature_grid_params}.

\begin{table}[htbp]
\centering
\caption{Hyperparameter search space for the feature-importance and selection pipeline.}
\label{tab:feature_grid_params}

\begin{tabular}{ll}
\toprule
\textbf{Parameter} & \textbf{Search Range or Setting} \\
\midrule

Evaluation targets 
& \emph{phase}, \emph{type}, \emph{model}, \emph{task}, \emph{combined model--task} \\

Time-window length ($\Delta t$) 
& 0.1~s, 0.3~s, 0.5~s, 0.7~s, 0.9~s, 1~s, 1.5~s, 2~s, 3~s, 4~s, 5~s \\

$z$-score (confidence bound) 
& 1.28, 1.645, 2.33 \\

Correlation threshold ($\tau$) 
& 0.95, 0.975, 0.99 \\

Top-$N$ features 
& 1--10, 25, 50, 75, 100, 500, 1000, 2000, 3000, 4000, all \\

\bottomrule
\end{tabular}
\end{table}

Each grid point represents one combination of $(\Delta t, z, \tau, N)$ and yields an average macro-F1 score across targets. 
All grid evaluations use the same ETs configuration with $n_{\text{estimators}}{=}256$ and a fixed random seed of~42 to ensure reproducibility.
All scripts and configuration files required to reproduce this grid search will be available in the project repository\footnote{The repository will be made publicly available after acceptance of this paper.}.

\section{Classifier implementation}
\label{app:classifiers_implemetation}

All classifiers share identical preprocessing, per-fold normalisation, and deterministic training settings.  
Random seeds are fixed across Python, NumPy, and PyTorch; cuDNN is set to deterministic mode to ensure reproducibility.

\subsection{Classification model}

\paragraph{Extra Trees.}
The ET classifier~\cite{10.1007/s10994-006-6226-1} serves as a lightweight feature-based baseline.  
For each workload run, it takes the six summary statistics (minimum, maximum, mean, median, FFT energy, and linear trend), computed for each of the 13 selected telemetry columns over the complete run, yielding a 78-dimensional input vector.
The ensemble uses 256 trees (maximum depth~12, minimum leaf size~10, \texttt{max\_features=`sqrt'}).
Tree ensembles are invariant to monotonic feature scaling and can handle heterogeneous feature units such as percentages, bytes, or counts, without per-feature normalisation.
Because this baseline requires the start and end times of each run, it serves as a reference point for the window-based sequence models rather than as a candidate for online deployment.

\paragraph{Gaussian Process.}
GPs~\cite{Rasmussen2004} provide a probabilistic framework for modelling temporal correlations in time-series data. In this work, we fit a set of GP hyperparameters to data from each class to create a ``fingerprint'' of the given class, which we then use at inference time to infer class probabilities as follows:

Let each ML workload class $c \in \{1, \dots, C\}$ have multiple time-series segments $\mathcal{D}_c = (\tau_{c,1}, \dots, \tau_{c,n_c})$.  
For each class, we fit hyperparameters $\theta_c$—parameterising the GP mean, kernel, and likelihood—by maximising the log likelihood:
\begin{equation}
    \theta_c = \arg\max_\theta \sum_i \log \mathbb{P}[\tau_{c,i} \mid \theta_c].
\end{equation}

At inference time, given a test sequence $\tau_{\text{test}} = (X_{\text{test}}, Y_{\text{test}})$ and a prior class distribution $\mathbb{P}[c]$,  
the posterior probability of class $c$ is computed as
\begin{equation}
    \mathbb{P}[c \mid \tau_{\text{test}}] = 
    \frac{\mathbb{P}[c] \cdot \mathbb{P}[\tau_{\text{test}} \mid c; \theta_c]}{\mathbb{P}[\tau_{\text{test}}]}.
\end{equation}

We employ a multitask GP with a learned constant mean per feature and a Matérn kernel (rank 16). The multitask likelihood uses rank 32. Hyperparameters are optimised by gradient ascent on the log likelihood for 1000 steps using the Adam optimiser,  
with a learning rate exponentially decaying from 0.1 to 0.001. A more complex kernel adding a Spectral Mixture sub-component to track periodicity and a rational-quadratic component for non-smooth variation yielded comparable results in preliminary experiments, so we adopt the simpler configuration.

\paragraph{LSTM.}
The LSTM~\cite{hochreiter1997long} model processes per-timestep features through a two-layer feed-forward block with ReLU activation, dropout (0.3), and LayerNorm, followed by a two-layer LSTM (\emph{hidden\_dim=32}) and an eight-head self-attention layer.  
Mean pooling aggregates temporal outputs, which are then passed through an MLP classifier with BatchNorm.  
Training uses Adam (\emph{lr=1e-3}, weight decay~1e-4) with early stopping based on validation accuracy.

\paragraph{Transformer.}
The Transformer~\cite{vaswani2017attention} model projects inputs to a model dimension of \emph{d\_model=64} using a two-layer projection and adds fixed random positional encodings generated with seed~42.
The projected sequences are processed by a three-layer Transformer encoder (\emph{nhead=8}, dropout~0.1).  
Global average pooling followed by a two-layer classifier produces the final logits.

\paragraph{Conformer.}
The Conformer~\cite{gulati2020conformerconvolutionaugmentedtransformerspeech} model first projects inputs to a model dimension of \emph{d\_model=64} using a two-layer projection and adds fixed sinusoidal positional encodings.
The projected sequences are processed by three Conformer blocks (\emph{nhead=8}, dropout~0.1).
Each convolution module applies layer normalisation, pointwise convolution, GLU, depthwise convolution (kernel size~3), batch normalisation, SiLU, a second pointwise convolution, and dropout~0.1 before residual addition.
Global average pooling followed by a three-layer classifier produces the final logits.

Table~\ref{tab:model_summary_vertical} summarises the detailed configurations of the models evaluated in this study, including their input types, temporal modelling strategies, main architectures, and key hyperparameters.

\begin{table}[htbp]
\centering
\caption{Detailed configurations of the five classification models.}
\label{tab:model_summary_vertical}

\small

\begin{tabularx}{\linewidth}{@{}ll>{\raggedright\arraybackslash}X@{}}
\toprule
\textbf{Attribute} & \textbf{Model} & \textbf{Description} \\
\midrule
Input type
& ET          & Run-level summary statistics (78-dim) \\
& GP          & Contiguous time-series sequences \\
& LSTM        & Contiguous time-series sequences \\
& Transformer & Contiguous time-series sequences \\
& Conformer   & Contiguous time-series sequences \\
\midrule
Temporal modelling
& ET          & None (whole-run aggregate) \\
& GP          & Short-term temporal correlations \\
& LSTM        & Recurrent (forward) + self-attention \\
& Transformer & Full-window self-attention \\
& Conformer   & Full-window self-attention + convolution \\
\midrule
Main architecture
& ET          & 256 trees, depth 12 \\
& GP          & Per-class multitask GP \\
& LSTM        & 2-layer LSTM + 8-head attention \\
& Transformer & 3-layer Transformer encoder \\
& Conformer   & 3 Conformer blocks (macaron FFN + 8-head attention + conv) \\
\midrule
Key parameters
& ET          & $n_{\text{estimators}}=256$, $d_{\max}=12$, $m_{\text{leaf}}=10$ \\
& GP          & Mat\'ern kernel; task rank 16, likelihood rank 32 \\
& LSTM        & $h_{\text{dim}}=32$, $n_{\text{layers}}=2$, dropout $=0.3$ \\
& Transformer & $d_{\text{model}}=64$, $n_{\text{heads}}=8$, dropout $=0.1$ \\
& Conformer   & $d_{\text{model}}=64$, $n_{\text{heads}}=8$, dropout $=0.1$, $k_{\text{conv}}=3$ \\
\midrule
Optimiser / LR
& ET          & --- \\
& GP          & Adam, $10^{-1}\to 10^{-3}$ (exp.\ decay) \\
& LSTM        & Adam, $10^{-3}$ (weight decay $10^{-4}$) \\
& Transformer & Adam, $10^{-3}$ \\
& Conformer   & Adam, $10^{-3}$ \\
\bottomrule
\end{tabularx}
\end{table}

\subsection{Training and evaluation protocol.}
All classifiers are trained and evaluated under identical conditions.  
Datasets are split at the event level rather than by individual samples to avoid temporal or contextual leakage across correlated traces.  
Each model is trained on the training subset and evaluated on disjoint test events,  
following the quota-aware group-splitting procedure described in Appendix~\ref{app:quota_split}.  
Reported metrics are averaged over five stratified $k$-fold runs using distinct random seeds.

\section{Quota-aware sampling and leakage-free group splitting}
\label{app:quota_split}

To ensure balanced class coverage and prevent cross-event leakage, the dataset construction pipeline employs a quota-aware sampling and event-level splitting procedure.

Sampling quotas are computed for each class~$c$ as
\[
    q_c = \min\!\left(\max\!\left(1, \mathrm{round}\!\left(\frac{\mathrm{cap} \cdot n_c}{\sum_j n_j}\right)\right), \mathrm{max\_per\_class}\right),
\]
where $n_c$ denotes the number of available samples for class~$c$.

Each event contributes a subset of samples according to its per-class quotas.
Train–test partitions are generated at the event level rather than the sample level, ensuring that (1) all classes are represented in each test split, and (2) train and test sets remain strictly disjoint across events.

\section{Experimental setup for classification models}
\label{app:ExperimentEnvironment}

This section summarises the hardware and software environments used for model training and inference latency measurements. 
The training configurations and evaluation procedures are described to ensure reproducibility.

\subsection{Training and evaluation environment}

Classifier training and evaluation are performed on the Arcus-HTC cluster at the University of Oxford Advanced Research Computing (ARC) facility.
The experiments use individual compute nodes equipped with NVIDIA V100, A100, or H100 GPUs, depending on scheduler allocation.

The compute environment consists of:

\texttt{CPUs:} Intel Xeon Gold or Platinum processors

\texttt{Memory:} 384\,GB--1.5\,TB RAM per node

\texttt{GPUs:} NVIDIA V100 (32\,GB), A100 (40\,GB), or H100 (80--94\,GB)

\texttt{Operating System:} AlmaLinux~9.4 (Linux~x86\_64)

Training tasks use GPU acceleration for LSTM, Transformer, Conformer, and GPs, while ETs are trained on CPU.
GPU assignments vary across experiments according to cluster availability.

\subsection{Software environment}

All experiments are conducted within a unified Conda environment.  
The environment is based on Python~3.10 and includes the following key dependencies:

\texttt{PyTorch}~2.5.1 (with \texttt{CUDA}~11.8, \texttt{cuDNN}~9.1.0) for LSTM, Transformer and Conformer models,

\texttt{GPyTorch}~1.11 for Gaussian Process models,

\texttt{scikit-learn}~1.7.2 for ExtraTrees, preprocessing and cross-validation,

\texttt{RAPIDS cuML/cuDF}~23.12 for GPU-accelerated data processing,

\texttt{NumPy}~1.24.4, \texttt{Pandas}~1.5.3, \texttt{SciPy}~1.15.2 for numerical computation.

All dependencies are managed through Conda channels (\texttt{pytorch}, \texttt{nvidia}, \texttt{rapidsai}, and \texttt{conda-forge}).  
The complete environment specification is available as \texttt{environment.yml} and will be released publicly upon paper acceptance.

\subsection{Latency measurement environment}
\label{appsubsec:LatencyMeasurementEnvironment}

Inference latency is measured separately from model training on a dedicated workstation under a CPU-only configuration, reflecting on-premises, real-time deployment without GPU acceleration.

The workstation is equipped with:

\texttt{CPU:} AMD Ryzen Threadripper PRO 5955WX
(16~cores, 32~threads, observed clock frequencies: 1.8--4.0\,GHz)

\texttt{Memory:} 128\,GB DDR4 RAM

\texttt{Operating System:} Ubuntu~22.04.5~LTS (Linux~x86\_64)

All classifiers are evaluated in single-threaded CPU mode, using the trained models obtained from the training experiments. CPU numerical libraries are restricted to a single thread through \texttt{OMP\_NUM\_THREADS}, \texttt{MKL\_NUM\_THREADS}, and \texttt{OPENBLAS\_NUM\_THREADS}.
No GPU acceleration is used during latency measurements.

\section{Metric dimensionality scaling}
\label{app:cpu_gpu_metrics_table}

Table~\ref{tab:cpu_gpu_metrics} lists the number of metric inputs for different combinations of CPU cores and GPU counts.
The total dimensionality increases approximately linearly with hardware parallelism, primarily due to per-GPU measurements.

\begin{table}[htbp]
\centering
\caption{Number of metric inputs for different combinations of CPU cores and GPU counts.}
\label{tab:cpu_gpu_metrics}
\begin{tabular}{rcccccc}
\toprule
& \multicolumn{6}{c}{\textbf{GPU count}} \\
\cmidrule(lr){2-7}
\textbf{CPU cores} & \textbf{1} & \textbf{2} & \textbf{4} & \textbf{8} & \textbf{16} & \textbf{$\cdots$} \\
\midrule
\textbf{16} & 8 & 13          & 23 & 43  & 83  & $\cdots$ \\
\textbf{32} & 8 & 13          & 23 & 43  & 83 & $\cdots$ \\
\textbf{48} & 8 & \textbf{13} & 23 & 43  & 83 & $\cdots$ \\
\textbf{64} & 8 & 13          & 23 & 43 & 83 & $\cdots$ \\
\textbf{$\vdots$} & $\vdots$ & $\vdots$ & $\vdots$ & $\vdots$ & $\vdots$ & $\ddots$ \\
\bottomrule
\end{tabular}
\end{table}

\clearpage
\section{Additional confusion matrices}\label{app:CM_figure}

\begin{figure}[htbp]
  \centering
  \includegraphics[width=\linewidth]{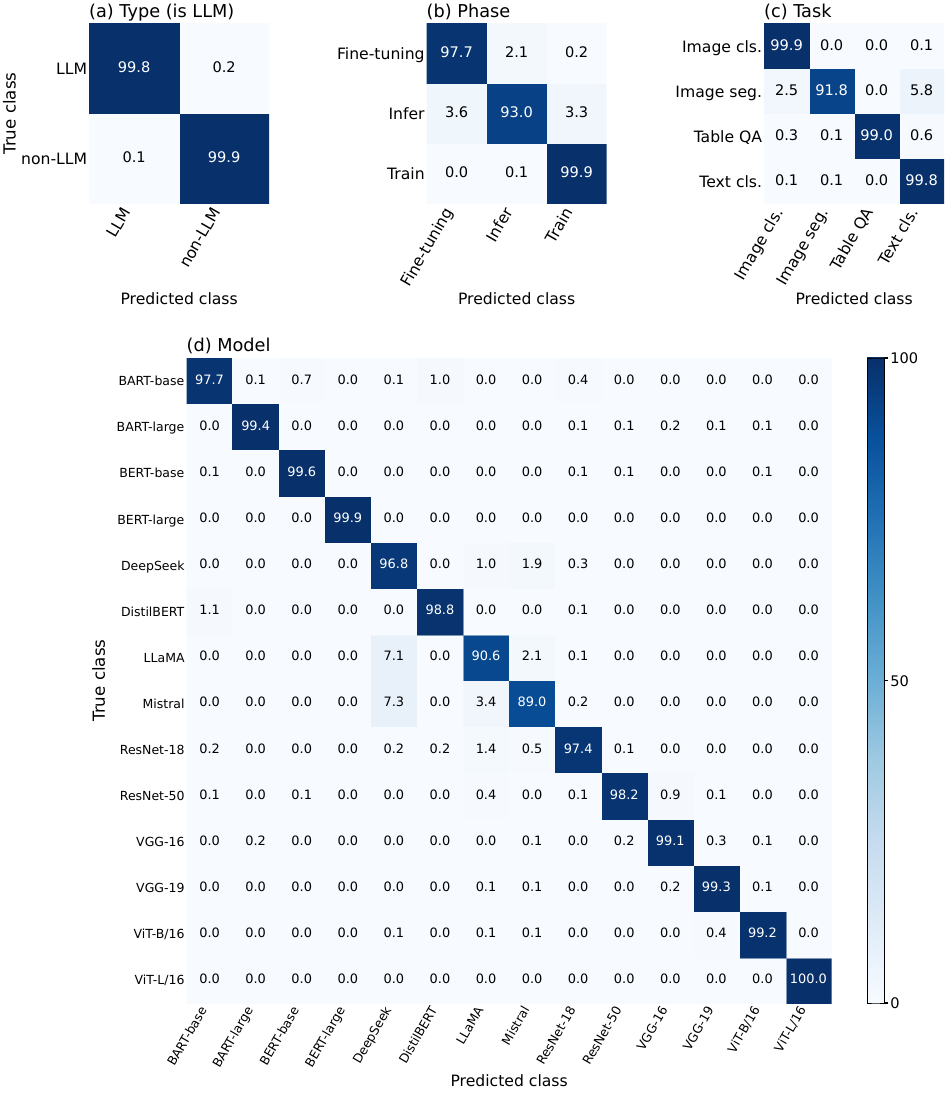}
  \caption{Confusion matrices of the Conformer classifier for type, phase, task, and model classification.}
  \label{fig:cmall-wide}
\end{figure}

Figure~\ref{fig:cmall-wide} presents the pooled confusion matrices of the Conformer classifier across five cross-validation folds for the type, phase, task, and model classification targets.
Each matrix is row-normalised and expressed as percentages, with rows representing ground-truth labels and columns representing predicted labels.
The corresponding model--task confusion matrix is presented in Figure~\ref{fig:cmall-d}.

\end{document}